\PassOptionsToPackage{table}{xcolor}
\documentclass[10pt,twocolumn,letterpaper]{article}

\usepackage{cvpr}              % To produce the CAMERA-READY version
\usepackage{multirow}
\usepackage[table]{xcolor}     % \cellcolor

\definecolor{cvprblue}{rgb}{0.21,0.49,0.74}
\usepackage[pagebackref,breaklinks,colorlinks,allcolors=cvprblue]{hyperref}
\usepackage[table]{xcolor}   % loads colortbl
\usepackage{arydshln}        % after colortbl
\newcommand{\na}[1]{\cellcolor{white!15}\textcolor{black}{#1}}

\definecolor{davidblue}{RGB}{0,102,204}

\definecolor{saracolor}{RGB}{206,87,255}

\definecolor{mariacolor}{RGB}{204,10,0}

\def\confName{CVPR}
\def\confYear{2027}

\title{Multi-Camera for Multi-Illuminant White Balance}

\author{
Sara Lumbreras-Navarro$^{1,2}$ \quad
David Serrano-Lozano$^{1,2}$ \quad
Michael S. Brown$^{3}$ \\
Maria Vanrell$^{1,2}$ \quad
Javier Vazquez-Corral$^{1,2}$ \\[1ex]
$^{1}$Universitat Aut\`onoma de Barcelona \qquad
$^{2}$Computer Vision Center \qquad
$^{3}$York University \\
{\tt\small \{slumbreras, dserrano, maria, jvazquez\}@cvc.uab.cat \quad mbrown@york.ca}
}

\usepackage{arydshln}

\usepackage{xspace}

\newcommand{\best}[1]{\cellcolor{red!20}#1}
\newcommand{\second}[1]{\cellcolor{yellow!15}#1}
\newcommand{\bestcap}[1]{{\setlength{\fboxsep}{1pt}\colorbox{red!20}{\strut #1}}}
\newcommand{\secondcap}[1]{{\setlength{\fboxsep}{1pt}\colorbox{yellow!15}{\strut #1}}}

\usepackage{pifont}
\begin{document}

\twocolumn[{%
\renewcommand\twocolumn[1][]{#1}%
\maketitle
\centering
\captionsetup{type=figure}
\includegraphics[width=1.0\linewidth]{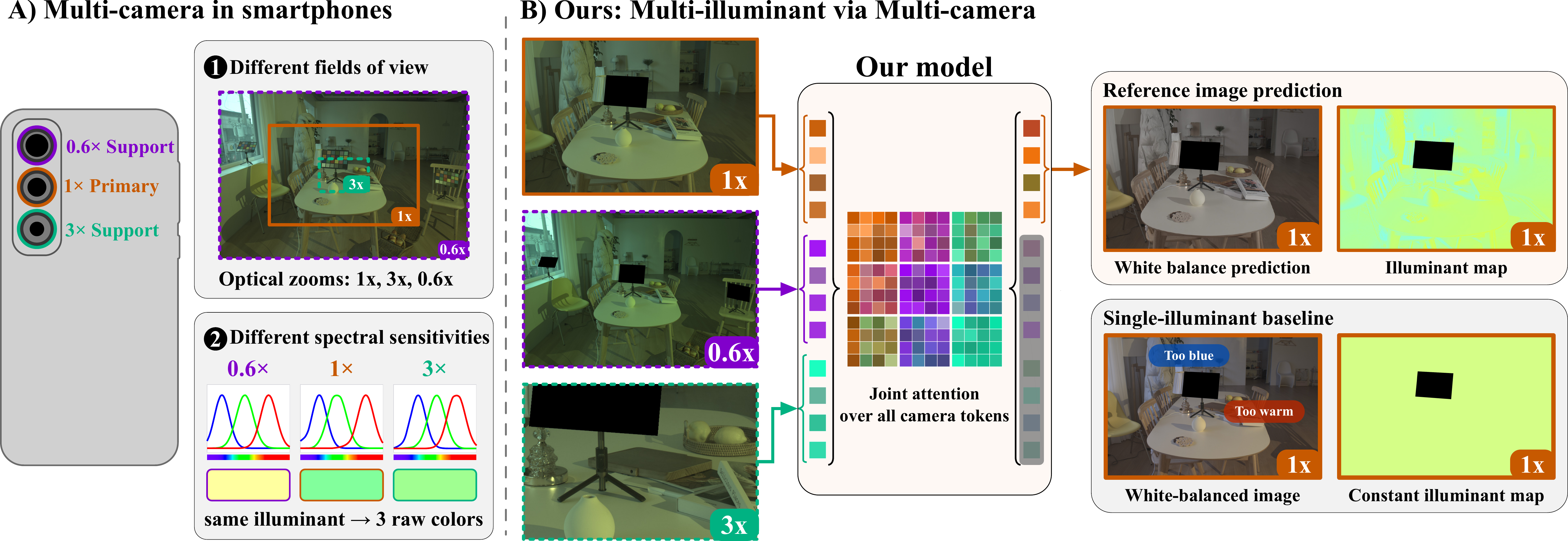}
%\vspace{-6mm}
\caption{Multi-illuminant white balance with multiple smartphone cameras. (A) Smartphones capture a scene with several cameras (here 0.6×, 1×, and 3×) that differ in field of view (wider views reveal more light sources) and spectral sensitivity (different raw colors for the same surface). (B) Our model uses all views to white balance the primary view under mixed lighting, while a single-illuminant method leaves residual color casts.}
\label{fig:teaser}
\vspace{2em}
}]

% ============================================================
% ABSTRACT
% ============================================================

\begin{abstract}
Multi-illuminant white balance from a single image remains challenging because recovering per-pixel illumination is highly ill-posed. The rear cameras on most smartphones offer an opportunity to address the problem with multiple images of the same scene. The extra views provide two complementary cues: wider fields of view that reveal light sources outside the primary view, and different spectral sensitivities that yield distinct responses to the same surface under the same light. We introduce a multi-view transformer that fuses all views with one joint attention block and performs per-pixel white balance of a designated primary view. The model needs no registration and handles any number of views at a fixed parameter count of just 164K, independent of the number of input views. Lacking multi-camera data with per-pixel ground truth, we simulate such data from an existing mixed-illuminant dataset. On simulated and real multi-illuminant camera pairs, our method reduces mean angular error by 25--35\% over the best multi-camera baseline. Code and data will be released upon acceptance.
%On single images, our model outperforms the state-of-the-art AID by \textcolor{red}{7--11\%} with only 164K parameters. 
\end{abstract}

% ============================================================
% INTRODUCTION
% ============================================================

\section{Introduction}
\label{sec:intro}

Auto white balance (AWB) is a fundamental step in the camera processing pipeline and is usually formulated as a global illuminant-estimation problem~\cite{van2007edge,vazquez2011color,finlayson2004shades,gehler2008bayesian,forsyth1990gamut,barron2015convolutional,FFCC,FC4,C4}.
The camera's AWB module estimates the scene illuminant and compensates for the illuminant with a per-channel gain. This formulation implicitly assumes that the entire scene is lit by a single illuminant. Many everyday scenes violate this assumption, such as indoor spaces lit by both warm lamps and daylight. In such cases, the illumination color varies across the image, and a single global correction can only partially correct the image. Handling these scenes requires estimating the illumination at every pixel, a considerably harder problem that has motivated dedicated multi-illuminant methods and datasets~\cite{LSMI,AID,IFFCC,TransformerWB,afifi2022auto}.

Modern smartphones have multiple rear cameras, typically to support capture at different zoom levels, e.g., an ultra-wide ($0.6\times$), a wide ($1\times$), and a telephoto ($3\times$ or more). These cameras offer an opportunity to address the problem with multiple images of the same scene. The cameras also have different spectral sensitivities due to differences in the respective sensor's color filter arrays and lens optics. Observing a scene with two different spectral sensitivities has been shown to help single-illuminant estimation~\cite{Chromagenic, finlayson2005chromagenic}, and Abdelhamed et al.~\cite{TwoCam} applied this idea to the two rear cameras of a smartphone. We hypothesize that, for the multi-illuminant problem, the additional cameras provide two complementary cues: (i) wider fields of view (FOVs) that reveal scene content and light sources outside the primary view (the camera being white-balanced), and (ii) additional spectral samples of the scene from sensors with different sensitivities.

Exploiting these cues for multi-illuminant white balance is not straightforward, however. Existing multi-camera methods estimate a single global illuminant~\cite{TwoCam,cogo2026leveraging}. For instance, Abdelhamed et al.~\cite{TwoCam} summarize the relation between two cameras with a single $3\times3$ transform, which holds only under one illuminant. Under mixed lighting, this relation varies across the image, so a single global transform no longer applies. Moreover, the cameras are not aligned as the views differ in FOV, resolution, and viewpoint, so pixels do not correspond across views. Registering the views is error-prone due to parallax, and cropping the views to a common FOV discards the extra context provided by the wider cameras. In addition, phones differ in the number of cameras, and any camera may serve as the main one. Finally, no existing dataset provides multi-camera captures of mixed-illuminant scenes with per-pixel ground truth.

We propose a multi-camera approach to multi-illuminant white balance. Given images captured simultaneously by several cameras, our model predicts the white-balanced image of a primary camera, from which the per-pixel illuminant map follows directly. Each view is encoded independently with shared weights, and all views exchange information through a single joint attention block over the patch tokens. Since tokens attend to each other by content, the views require no registration, and the wider cameras contribute the full FOV. Joint attention suits color constancy because auxiliary views provide additional evidence about the shared illumination without requiring pixel-accurate correspondence.

All views are processed by a shared encoder and fused through attention, so the number of parameters is independent of the number of input views. Additional cameras add context without increasing model size. \Cref{fig:teaser} illustrates our approach. To train the model, we extend cross-camera augmentation~\cite{ccmnet} to mixed-illuminant scenes, simulating multi-camera captures from the LSMI dataset~\cite{LSMI}. We evaluate on real multi-camera pairs from LSMI, simulated multi-camera pairs, and real three-camera smartphone captures from S25U~\cite{s25u}, the latter with a single illuminant per scene.

\noindent Specifically, we make the following contributions:
\begin{itemize}
    \item We introduce a multi-camera approach to multi-illuminant white balance that exploits both the wider context and the spectral diversity of additional smartphone cameras, together with a training protocol that simulates multi-camera mixed-illuminant captures from existing single-camera data.
    \item We develop a lightweight, registration-free multi-view transformer that fuses any number of unaligned views through joint attention and white balances a designated primary view.
    \item We demonstrate improvements over existing multi-camera methods on simulated and real multi-illuminant camera pairs and on real three-camera smartphone captures.
\end{itemize}

% ============================================================
% RELATED WORK
% ============================================================
\vspace{4mm}
\section{Related Work}

\subsection{Multi-illuminant white balance}
Most white balance methods, both statistical~\cite{buchsbaum1980spatial,van2007edge,finlayson2004shades} and learning-based~\cite{barron2015convolutional,FFCC,FC4, C4}, estimate a single illuminant per image. Early methods for mixed illumination estimated illuminants locally on patches or segments and combined the estimates~\cite{gijsenij2012multiple,beigpour2014multi}, or modeled each pixel as a mixture of two light sources~\cite{hsu2008light}. Others used an additional flash capture~\cite{hui2016white} or learned to separate each light's contribution from a single image~\cite{hui2019learning}. Learning-based methods now predict per-pixel illumination using CNNs~\cite{bianco2017single}, GANs~\cite{sidorov2019conditional}, multi-task learning~\cite{li2022mimt}, or slot attention to decompose the scene into individual illuminants~\cite{AID}. IFFCC~\cite{IFFCC} extends FFCC~\cite{FFCC} to spatially varying illumination at very low cost. A related line of work operates on rendered sRGB images and fuses several white-balance presets of the same capture~\cite{afifi2022auto,kinli2023stylewb,TransformerWB}. Progress in this area has been driven by multi-illuminant datasets with per-pixel ground truth~\cite{beigpour2014multi,LSMI,domislovic2023shadows}. All these methods rely on a single camera, whereas methods that combine several cameras estimate only one illuminant per scene~\cite{TwoCam,cogo2026leveraging}. Combining multiple captures is not straightforward, but we argue that multi-camera capture is particularly well suited to mixed illumination, since each additional camera provides new evidence about how the light varies across the scene.

\begin{figure*}[t]
  \centering
  \includegraphics[width=\linewidth]{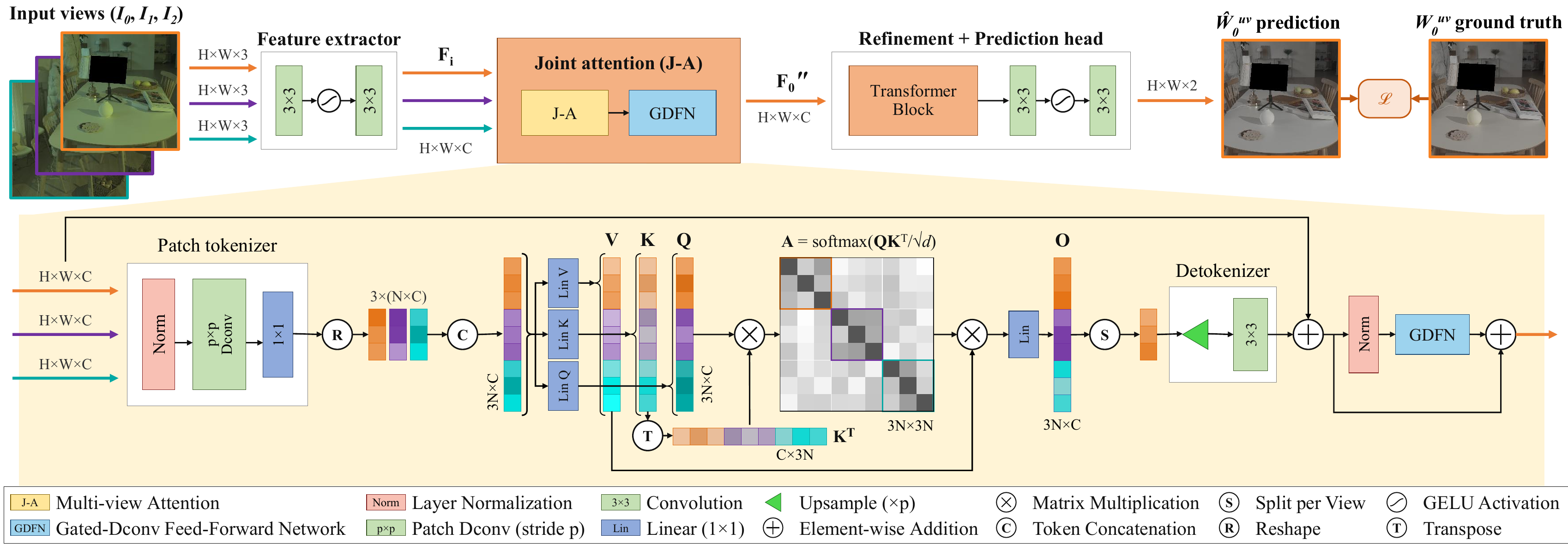}
  %\vspace{-3mm}
  \caption{Overview of our proposed architecture. Features from the three camera views are tokenized and fused by joint attention, where every token attends to all tokens across views. The prediction head decodes the fused primary-view features $\mathbf{F}_0''$ into a per-pixel chrominance of the white-balanced image $\hat{W}_0$, supervised by the ground truth $W_0$.}
  \label{fig:model_main}
\end{figure*}

\subsection{White balance from multiple observations}
Another way to reduce the ambiguity of illuminant estimation is to observe the scene more than once. The chromagenic constraint~\cite{Chromagenic, finlayson2005chromagenic} pairs an image with a second one captured through a colored filter. Under suitable imaging assumptions, the corresponding RGB responses are approximately related by a linear transformation that depends on both the scene illuminant and the filter. Illuminant estimation is then performed by selecting the candidate transformation that best explains the observed correspondences. Abdelhamed et al.~\cite{TwoCam} applied this idea to the two rear cameras of a smartphone, whose sensors have different spectral sensitivities, and fed the $3\times3$ transform between the two images to a small network. More recently, Cogo et al.~\cite{cogo2026leveraging} combined an RGB camera with an auxiliary multispectral sensor for color correction. Multiple observations from the same camera have also been used. Afifi et al.~\cite{afifi2024optimizing} exploit the chromatic differences between long- and short-exposure RAW images in dual-exposure HDR imaging, introducing a dual-exposure feature to guide global illuminant estimation. Temporal methods estimate the illuminant of a frame from the preceding frames~\cite{qian2017recurrent}, and C5~\cite{afifi2021c5} uses additional unlabeled images from the target camera to adapt to unseen sensors. Our method builds on the same idea of observing the scene more than once, but uses the extra views to recover spatially varying illumination, without requiring the views to be registered or to share the same FOV. Unlike the chromagenic approaches, our model imposes no explicit inter-camera constraint; the views are fused by learned attention.

\subsection{Multi-camera imaging}
The multiple cameras of modern smartphones have been exploited for super-resolution~\cite{wang2021dual,zhang2024self}, hybrid zoom~\cite{wu2023efficient}, reference-based video super-resolution~\cite{lee2022reference}, and deblurring~\cite{lai2022face}. 
These works transfer detail from an auxiliary camera to the main one, and rely on explicit alignment or dense correspondences between views. Color is different: the illumination is a property of the scene, so an auxiliary view can help without pixel-accurate registration. We exploit this through joint self-attention over the tokens of all views, a mechanism popularized in multi-view generation~\cite{mvdream}, decomposition~\cite{du2025idt}, and editing~\cite{li2026syncfix, serranolozano2026synclight}, which lets each token gather information from any location in any view.

% ============================================================
% METHOD
% ============================================================
\section{Method}\label{sec:method}

Given multiple unregistered views of a scene captured by different cameras, our goal is to white balance the primary camera view, using the remaining views as supporting cues. Our architecture builds on the multi-illuminant model of~\cite{TransformerWB}, which fuses several renderings of the same capture by concatenating the renderings along the channel dimension. Concatenation assumes pixel-aligned inputs, which holds for renderings of a single image but not for smartphone cameras that differ in FOV and viewpoint. We  keep the transformer refinement block and prediction head of~\cite{TransformerWB}, and replace concatenation with joint attention over the patch tokens of all views, inspired by multi-view diffusion~\cite{mvdream,serranolozano2026synclight}. Joint attention exchanges information between any number of views without requiring alignment. The model is trained end-to-end with supervision on the primary view only. \Cref{fig:model_main} gives an overview.

\subsection{Problem formulation}\label{sec:formulation}
Let $\{I_i\}_{i=0}^{M}$, with $I_i \in \mathbb{R}^{H\times W\times 3}$, be RAW images captured simultaneously by the rear cameras of a smartphone, where $I_0$ is the view of the primary camera that we want to white balance and $I_1,\dots,I_M$ are the views of $M$ support cameras. Each pixel is modeled as the channel-wise product, $\odot$, of the white-balanced image $W$ and an illuminant $L$ that may vary spatially, e.g., in multi-illuminant scenes~\cite{hsu2008light,gijsenij2012multiple,LSMI}:
\begin{equation}
  I(x) = W(x) \odot L(x).
  \label{eq:image_formation}
\end{equation}
As in~\cite{barron2015convolutional,LSMI}, we work in log-chrominance ($uv$) space, which turns this product into a sum and is invariant to the intensity of the illuminant. Our network $f_\theta$ predicts the chrominance of the white-balanced primary image 
\begin{equation}
  \hat{W}^{uv}_{0} = f_\theta\big(\{I_i\}_{i=0}^{M}\big),
  \label{eq:prediction}
\end{equation}
from which the illuminant map of the primary view follows as $\hat{L}^{uv}_0 = I^{uv}_0 - \hat{W}^{uv}_0$.

% ---------------------------------------------------------------------
\subsection{Architecture}\label{sec:arch}
The network consists of three stages (Fig.~\ref{fig:model_main}): a shallow feature extraction, a joint attention block, and a refinement plus prediction head. All views pass through the first two stages with shared weights, and only the joint attention block exchanges information across views. The final head operates on the primary view alone.

\vspace{-4mm}
\paragraph{Shared feature extraction.}

We map each view $i$, to features $\mathbf{F}_i \in \mathbb{R}^{H\times W\times C}$ using two $3{\times}3$ convolutions separated by a GELU activation. Because the weights are shared, any difference between the features of the same surface in two views comes from the cameras themselves, through their spectral sensitivities, scales, and viewpoints, rather than from view-specific encoders.

\vspace{-4mm}
\paragraph{Joint attention.}
We split each normalized feature map into non-overlapping $p{\times}p$ patches, as in ViT~\cite{VIT}. The patch embedding $P$ is a depthwise $p{\times}p$ convolution with stride $p$ followed by a pointwise convolution~\cite{howard2017mobilenets}. This gives $N = HW/p^2$ tokens per view, $\mathbf{T}_i = P\big(\mathrm{LN}(\mathbf{F}_i)\big) \in \mathbb{R}^{N\times C}$, where $\mathrm{LN}$ is a bias-free layer normalization applied over the $C$ channels at each pixel~\cite{Restormer}. As in~\cite{mvdream}, we concatenate the tokens of all views into a single sequence $\mathbf{T} = [\mathbf{T}_0,\dots,\mathbf{T}_M] \in \mathbb{R}^{(M+1)N\times C}$ and apply standard multi-head self-attention with $h$ heads. For each head, 

\begin{equation}
  \mathbf{A} = \mathrm{softmax}\!\Big(\tfrac{\mathbf{Q}\mathbf{K}^\top}{\sqrt{d}}\Big)
  \in \mathbb{R}^{(M+1)N\times (M+1)N},
  \label{eq:attn}
\end{equation}

where $\mathbf{Q},\mathbf{K},\mathbf{V}$ are linear projections of $\mathbf{T}$ and $d = C/h$. The attention matrix $\mathbf{A}$ is an $(M{+}1)\times(M{+}1)$ grid of blocks, each of size $N\times N$. Block $\mathbf{A}_{ij}$ contains the attention weights from tokens in view $i$ to tokens in view $j$. The diagonal blocks ($i=j$) capture intra-view attention, while the off-diagonal blocks ($i\neq j$) capture cross-view attention. Only the off-diagonal blocks allow information to flow between views. Since the softmax is applied across each row of the full attention matrix, each token distributes its attention across tokens from all views.
Following Sync\-Light~\cite{serranolozano2026synclight}, we omit positional and camera embeddings, so tokens interact based on content alone. No camera registration is needed, which saves preprocessing time and avoids errors from inaccurate registration. The spatial layout of the primary view is retained through the residual connection to $\mathbf{F}_0$ described next.

The outputs $\mathbf{Z} = \mathbf{A}\mathbf{V}$ of all heads are concatenated and linearly projected into $\mathbf{O} \in \mathbb{R}^{(M+1)N\times C}$, which we split back into per-view tokens $\mathbf{O}_i \in \mathbb{R}^{N\times C}$. We keep only the primary-view tokens $\mathbf{O}_0$, since we white balance only the primary view and these tokens already carry information from the support views through cross-view attention. We bring $\mathbf{O}_0$ back to full resolution with a detokenization module $D$, consisting of a nearest-neighbor upsampling by a factor $p$ followed by a $3{\times}3$ convolution~\cite{odena2016deconvolution}. The result is added to the primary view features $\mathbf{F}_0$ and refined by a gated-dconv feed-forward network (GDFN)~\cite{Restormer}:
\begin{align}
\mathbf{F}'_0 &= \mathbf{F}_0 + D(\mathbf{O}_0), \\
\mathbf{F}''_0 &= \mathbf{F}'_0 + \mathrm{GDFN}\big(\mathrm{LN}(\mathbf{F}'_0)\big).
\end{align}

\paragraph{Refinement and prediction head.}

The primary view features $\mathbf{F}''_0$ are further processed by a transformer block~\cite{Restormer}, which applies channel-wise (transposed) attention followed by a GDFN, both with pre-normalization and residual connections. Finally, a prediction head $H$ consisting of a $3{\times}3$ convolution, a GELU, and a second $3{\times}3$ convolution maps the refined features to two log-chrominance channels, yielding the white-balanced primary view $\hat{W}^{uv}_0 \in \mathbb{R}^{H\times W\times 2}$.

\subsection{Training}\label{sec:training}
We train the model with the mean squared error between the predicted and ground-truth white-balanced chrominance of the primary view, computed over its valid pixels $\Omega$, i.e., excluding color-checker pixels:
\begin{equation}
  \mathcal{L} = \frac{1}{|\Omega|} \sum_{x \in \Omega}
  \big\| \hat{W}^{uv}_0(x) - W^{uv}_0(x) \big\|_2^2 .
  \label{eq:loss_cam}
\end{equation}

% ============================================================
% EXPERIMENTS
% ============================================================
\section{Experiments}\label{sec:experiments}

\begin{table*}[t]
\centering
\caption{Angular error ($^\circ$) on LSMI pairs, measured on the primary view,
a center crop with half the FOV of the support view. The top block uses Nikon
and the bottom block uses Galaxy as the primary camera. The header row of each
block gives the support camera for every column group. Single and multi ill.\ denote test scenes with one and with two
or three illuminants. Highlighted \bestcap{best} and \secondcap{second-best}.}
\vspace{-2mm}
\small
\setlength{\aboverulesep}{0pt}
\setlength{\belowrulesep}{0pt}
\renewcommand{\arraystretch}{1.2}
\resizebox{\linewidth}{!}{%
\setlength{\tabcolsep}{4pt}%
\begin{tabular}{@{}lcccccc;{2pt/2pt}cccccc|cccccc@{}}
\toprule
 & \multicolumn{6}{c;{2pt/2pt}}{Real} & \multicolumn{12}{c@{}}{Simulated} \\
\cmidrule(lr){2-7} \cmidrule(l){8-19}
 & \multicolumn{3}{c}{Single ill.} & \multicolumn{3}{c;{2pt/2pt}}{Multi ill.}
 & \multicolumn{3}{c}{Single ill.} & \multicolumn{3}{c|}{Multi ill.}
 & \multicolumn{3}{c}{Single ill.} & \multicolumn{3}{c@{}}{Multi ill.} \\
\cmidrule(lr){2-4} \cmidrule(lr){5-7} \cmidrule(lr){8-10} \cmidrule(lr){11-13}
\cmidrule(lr){14-16} \cmidrule(l){17-19}
Method & Mean & Med. & Tri. & Mean & Med. & Tri.
       & Mean & Med. & Tri. & Mean & Med. & Tri.
       & Mean & Med. & Tri. & Mean & Med. & Tri. \\
%% ---------------------------------------------------------------- Nikon primary
\midrule
\textit{Nikon primary}
 & \multicolumn{6}{c;{2pt/2pt}}{\textit{Galaxy support}}
 & \multicolumn{6}{c|}{\textit{Galaxy support}}
 & \multicolumn{6}{c@{}}{\textit{Sony support}} \\
%\cmidrule(lr){2-7} \cmidrule(lr){8-13} \cmidrule(l){14-19}
LSMI-U \cite{LSMI}
& 1.94 & 1.56 & 1.65 & 2.67 & \second{1.98} & 2.26
& 1.79 & 1.37 & 1.49 & 2.75 & 1.97 & 2.28
& 1.79 & 1.37 & 1.49 & 2.75 & \second{1.97} & \second{2.28} \\
Two-cam \cite{TwoCam}
& 2.88 & 2.02 & 2.13 & \na{5.14} & \na{4.40} & \na{4.38}
& \best{0.38} & \best{0.19} & \best{0.21} & \na{8.86} & \na{4.92} & \na{5.45}
& 1.68 & \second{1.10} & \second{1.22} & \na{10.21} & \na{5.71} & \na{7.55} \\
ReMIWB \cite{TransformerWB}
& \second{1.68} & \second{1.32} & \second{1.48} & \second{2.44} & 2.27 & \second{2.25}
& 0.85 & 0.75 & 0.75 & \second{2.27} & \second{1.93} & \second{1.97}
& \second{1.64} & 1.43 & 1.48 & \second{2.67} & 2.31 & 2.31 \\
\cdashline{1-19}[2pt/2pt]
Ours
& \best{1.04} & \best{0.66} & \best{0.79} & \best{1.78} & \best{1.22} & \best{1.34}
& \second{0.39} & \second{0.30} & \second{0.33} & \best{1.63} & \best{1.30} & \best{1.36}
& \best{0.88} & \best{0.57} & \best{0.66} & \best{1.97} & \best{1.56} & \best{1.66} \\
%% ---------------------------------------------------------------- Galaxy primary
\midrule
\textit{Galaxy primary}
 & \multicolumn{6}{c;{2pt/2pt}}{\textit{Nikon support}}
 & \multicolumn{6}{c|}{\textit{Nikon support}}
 & \multicolumn{6}{c@{}}{\textit{Sony support}} \\
%\cmidrule(lr){2-7} \cmidrule(lr){8-13} \cmidrule(l){14-19}
LSMI-U \cite{LSMI}
& \second{1.74} & \second{1.04} & \second{1.16} & \second{2.38} & 2.18 & \second{2.22}
& 1.59 & 0.84 & 1.06 & 2.45 & 2.10 & 2.09
& 1.59 & 0.84 & 1.06 & 2.45 & 2.10 & 2.09 \\
Two-cam \cite{TwoCam}
& 3.55 & 2.25 & 2.57 & \na{5.67} & \na{4.84} & \na{4.89}
& \best{0.82} & \second{0.69} & \second{0.70} & \na{4.51} & \na{2.43} & \na{2.70}
& \best{0.83} & \second{0.71} & \second{0.72} & \na{4.44} & \na{2.64} & \na{3.16} \\
ReMIWB \cite{TransformerWB}
& 1.83 & 1.32 & 1.40 & 2.40 & \second{2.15} & \second{2.22}
& 1.41 & 1.24 & 1.21 & \second{2.29} & \second{1.89} & \second{1.98}
& 1.37 & 1.05 & 1.10 & \second{2.34} & \second{1.87} & \second{1.93} \\
\cdashline{1-19}[2pt/2pt]
Ours
& \best{1.26} & \best{0.76} & \best{0.83} & \best{1.55} & \best{1.25} & \best{1.33}
& \second{0.90} & \best{0.64} & \best{0.69} & \best{1.59} & \best{1.25} & \best{1.29}
& \second{0.84} & \best{0.51} & \best{0.59} & \best{1.62} & \best{1.18} & \best{1.28} \\
\bottomrule
\end{tabular}}
\label{tab:main}
\vspace{-1mm}
\end{table*}

We evaluate our method on scenes with both single and multiple illuminants, captured by multiple cameras that differ in spectral sensitivity and FOV. 

Existing multi-camera methods estimate a single global illuminant~\cite{TwoCam,cogo2026leveraging}, and existing multi-illuminant methods use a single camera~\cite{LSMI,AID,IFFCC}. We compare against the two closest approaches. Two-cam~\cite{TwoCam} uses a second camera but estimates a single global illuminant, which we apply uniformly across all pixels. ReMIWB~\cite{TransformerWB} predicts a white-balanced sRGB image by fusing multiple renderings of the same scene under different white-balance presets. We replace these renderings with the images from all cameras, providing the same input views as our method. As references, we also report single-image methods: LSMI-U~\cite{LSMI} for multi-illuminant scenes, and FC4~\cite{FC4} and C4~\cite{C4} for single-illuminant scenes. All multi-camera methods are retrained and evaluated using the same data splits. For LSMI-U, we used the authors' released weights for each camera.

\paragraph{Implementation details.}
We use $C = 48$ feature channels, $h = 8$ attention heads, a patch size of $p = 16$, and a GDFN expansion factor of $4$, resulting in a total of 164K parameters. We train the models for 3k epochs with a batch size of 24 using Adam~\cite{kingma2014adam} with an initial learning rate of $10^{-3}$. The learning rate is reduced to $10^{-4}$ over training using a cosine annealing schedule~\cite{loshchilov2016stochastic}, applied at each iteration. On LSMI, models are trained with two views: one primary and one support. On S25U, where more support views are available, models are trained with either two or three views. Evaluation uses the same number of views as training.

All input images have the same pixel dimensions but differ in FOV. During training, we apply random resized cropping to the view with the narrowest FOV, sampling crop scales from $[0.3, 1]$. In each support view, we take a window of the same pixel size centered on the same scene point, using the relative zoom factor between the cameras to locate the point. At test time, we use the center crop of all input views. All input crops are resized to $256{\times}256$. We select the checkpoint with the lowest mean angular error on the primary view of the validation set.

\vspace{2mm}

\subsection{Datasets}\label{sec:datasets}

We evaluate our method on three datasets. The first two assess multi-illuminant estimation using two-camera pairs, comprising both real and simulated captures. The third, used in our ablations, contains single-illuminant scenes captured simultaneously by a smartphone's three rear cameras.

\begin{figure*}[t!]
\newcommand{\lsmihead}[2]{\rlap{\hspace*{#1\textwidth}\makebox[0.132348\textwidth][c]{\footnotesize #2}}}%
\newcommand{\lsmiside}[1]{\parbox[c]{0.02\textwidth}{\centering\rotatebox{90}{\scriptsize #1}}}%
\noindent
\lsmihead{0.023273}{Support}%
\lsmihead{0.157403}{Primary}%
\lsmihead{0.328379}{LSMI~\cite{LSMI}}%
\lsmihead{0.462336}{Two-cam~\cite{TwoCam}}%
\lsmihead{0.596292}{ReMIWB~\cite{TransformerWB}}%
\lsmihead{0.730249}{Ours}%
\lsmihead{0.864205}{GT}\\[1pt]
\noindent
\lsmiside{(a) Primary: Nikon, Support: Galaxy}%
\parbox[c]{0.98\textwidth}{%
  \includegraphics[width=0.98\textwidth]{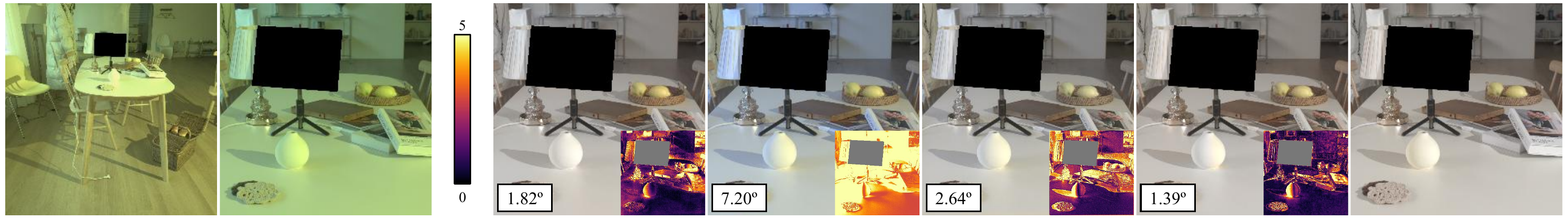}\\
  \includegraphics[width=0.98\textwidth]{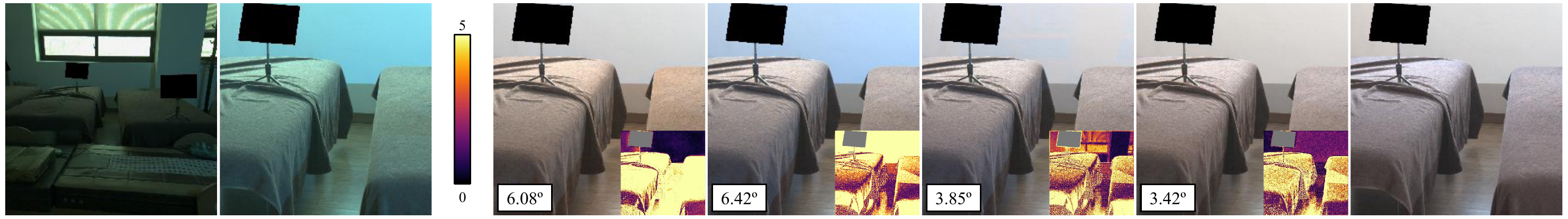}}\\[3pt]
% SARA: my favourites are 249, 439, 686, 752
%
\noindent
\lsmiside{(b) Primary: Galaxy, Support: Nikon}%
\parbox[c]{0.98\textwidth}{%
  \includegraphics[width=0.98\textwidth]{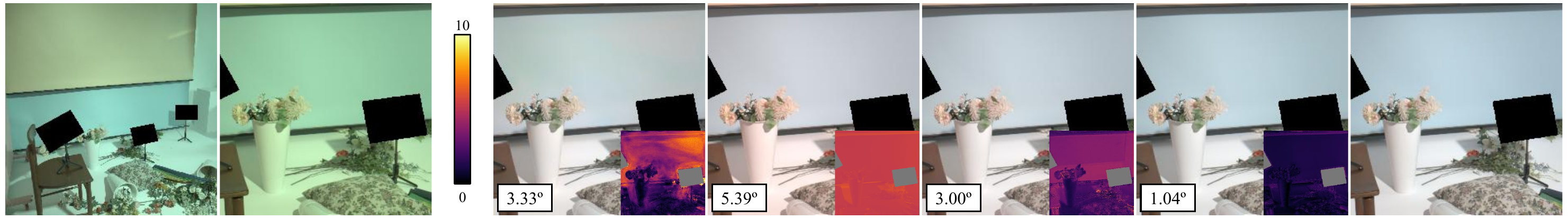}\\
  \includegraphics[width=0.98\textwidth]{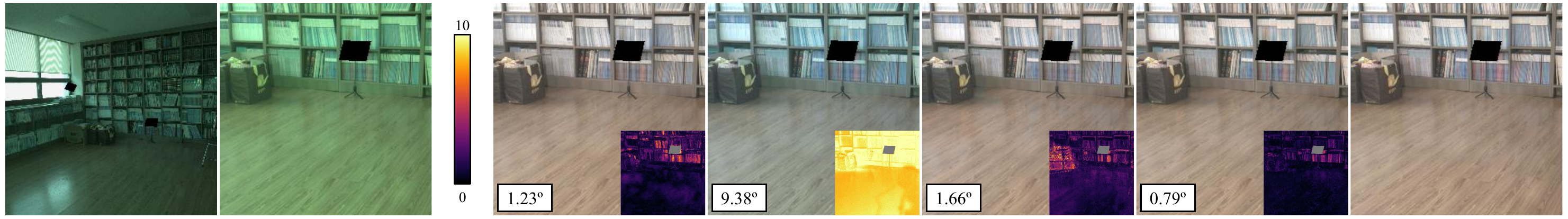}}
% SARA: my favourites are 391, 448, 161
\caption{Qualitative results on real pairs of the LSMI dataset. (a)~Nikon crop as primary view and Galaxy as support; (b)~Galaxy crop as primary view and Nikon as support. From left to right: the support image, the primary input image, the white-balanced outputs of LSMI-U, Two-cam, ReMIWB and our method, and the ground truth. The number in the bottom-left box is the mean angular error (º) of the per pixel illuminant with respect to the ground truth illuminant. The plot in the bottom-right is the per-pixel error. Images are shown in camera raw RGB with an sRGB gamma curve for better visualization.}
\label{fig:lsmi_qualitative_main}
\end{figure*}

\paragraph{LSMI real pairs.}
LSMI~\cite{LSMI} is a publicly available dataset that provides per-pixel illuminant ground truth for scenes under one, two, or three illuminants, captured with multiple cameras (Nikon, Sony, and Galaxy). Although LSMI is not distributed as a cross-camera dataset, some Nikon and Galaxy captures show the same scene under identical lighting conditions. We identify these pairs by filtering captures based on their timestamps and manually verifying each candidate pair. This process yields 655 real pairs out of the 955 Nikon images. We use the original splits provided with LSMI to assign the pairs to the training and evaluation sets. To approximate the narrower FOV of one camera in a smartphone, we take a center crop of each primary camera (either Nikon or Galaxy) image corresponding to half the FOV of the support camera, while retaining the full frame for the support view. Since the two cameras were not positioned at the same location, the overlap and relative scale between the views vary across scenes. As the Nikon is a DSLR, these real pairs test fusion across two devices rather than within a single phone.

\paragraph{LSMI with simulated cameras.}
In the real pairs, the relative position of the two cameras varies from scene to scene, whereas on a smartphone the cameras are fixed. For this reason, and to test more camera sensitivities, we simulate, for each camera image, additional views using the remaining two cameras (e.g., simulated Sony and Galaxy views for each Nikon image) by extending the camera-to-camera mapping of CCMNet~\cite{ccmnet} to scenes with multiple illuminants.

For each scene, LSMI provides captures with the lights switched on individually and cumulatively (first light 1, then lights 1 and 2, and so on). We recover the image under each light alone by subtracting consecutive captures (e.g., $I_2 = I_{1,2} - I_1$). We then map each single-light primary camera image to the raw space of a target camera using the color correction matrices of the two cameras. Finally, we sum the mapped images to obtain the simulated multi-illuminant image. Further details are provided in the supplementary material. As with the real pairs, we simulate a narrower FOV by taking a center crop of the primary image corresponding to half the camera FOV, while retaining the full frame for the simulated cameras.

\paragraph{S25U.}
Zhao et al.~\cite{s25u} captured 257 scenes using the three rear cameras of a Samsung Galaxy S25 Ultra: wide (W), telephoto (T), and super-telephoto (ST), yielding 771 raw images. The cameras have progressively narrower FOVs, from W to T to ST, and different sensor characteristics, providing both sources of variation exploited by our method (Sec.~\ref{sec:method}). 
For each image, the ground-truth illuminant is the estimate produced by the camera's automatic white balance (AWB) and stored in the raw metadata. This provides a single global illuminant per image, reflecting the manufacturer's rendering preferences rather than necessarily corresponding to a strictly neutral correction. Zhao et al.~\cite{s25u} show that these estimates are consistent across the three cameras after conversion to CIE XYZ. We use this dataset to train and evaluate all methods under the same three-fold cross-validation protocol.

\vspace{-0.2em}
\paragraph{Metrics.}
Following~\cite{LSMI, AID, TwoCam}, we report the angular error between the predicted and ground-truth illuminants for the primary camera. For multi-illuminant datasets, we compute the angular error at each pixel and average the error over the valid pixels of each image, excluding color-checker regions. For single-illuminant datasets, we first compute the mean illuminant of the predicted map and then compare the mean against the ground-truth illuminant. We report the mean, median, and trimean; MSE and additional camera combinations are in the supplementary material.

\begin{table*}[ht!]
\centering  
\caption{Mean and median angular error ($^\circ$) on S25U~\cite{s25u} under 3-fold cross-validation. For each primary camera, Support lists the cameras used as support. Single-image methods use the primary camera only. Two-cam accepts only one support camera while ReMIWB and our method accept additional support views. Highlighted \bestcap{best} and \secondcap{second-best} results per primary view.}
\vspace{-2mm}
\small
\setlength{\tabcolsep}{5pt}
\begin{tabular}{l l lcc@{\hspace{2em}}lcc@{\hspace{2em}}lcc}
\toprule
 & & \multicolumn{3}{c}{Primary: ST} & \multicolumn{3}{c}{Primary: T} & \multicolumn{3}{c}{Primary: W} \\
\cmidrule(lr){3-5}\cmidrule(lr){6-8}\cmidrule(lr){9-11}
Type & Method & Support & Mean & Median & Support & Mean & Median & Support & Mean & Median \\
\midrule
\multirow{2}{*}{Single-image}
 & FC4~\cite{FC4} & --- & 1.81 & 1.33 & --- & 1.67 & 1.34 & --- & 1.41 & 1.17 \\
 & C4~\cite{C4}   & --- & 2.31 & 1.44 & --- & 2.20 & 1.30 & --- & 1.43 & 0.62 \\
\midrule
\multirow{8}{*}{Multi-camera}
 & \multirow{2}{*}{Two-cam~\cite{TwoCam}}
     & T   & 2.61 & 2.00 & ST   & 3.42 & 2.08 & ST   & 3.81 & 2.27 \\
 & & W   & 2.52 & 1.92 & W    & 2.81 & 1.99 & T    & 4.34 & 3.53 \\
\cmidrule(lr){2-11}
 & \multirow{3}{*}{ReMIWB~\cite{TransformerWB}}
     & T   & 2.01 & 1.39 & ST   & 1.93 & 1.26 & ST   & 2.08 & 1.21 \\
 & & W   & 1.97 & 1.24 & W    & 1.79 & 1.23 & T    & 1.73 & 1.01 \\
 & & T+W & 1.88 & 1.21 & ST+W & 1.95 & \second{1.12} & ST+T & 1.86 & 1.19 \\
\cmidrule(lr){2-11}
 & \multirow{3}{*}{Ours}
     & T   & \second{1.44} & \best{0.94} & ST   & 1.71 & 1.13                   & ST   & \best{1.13} & 0.78 \\
 & & W   & 1.52 & \second{0.98}          & W    & \second{1.58} & \second{1.12} & T    & 1.20 & \best{0.60} \\
 & & T+W & \best{1.41} & \best{0.94}     & ST+W & \best{1.39}   & \best{1.03}   & ST+T & \second{1.19} & \second{0.61} \\
\bottomrule
\end{tabular}
\label{tab:results_s25}
\end{table*}

\subsection{Quantitative Results} \label{sec:quan_results}

\paragraph{Multi-camera multi-illuminant: LSMI.}
All models receive a small FOV image (crop of the full-frame) as the primary input and a large FOV image (full-frame) image as the support input. We report the results for both Nikon and Galaxy as primary view. Results on Sony camera as primary are presented in the Supplementary. Two-cam predicts a single global illuminant and is trained on single-illuminant images, including those recovered by subtracting consecutive cumulative captures (e.g., $I_2 = I_{1,2} - I_1$). For multi-illuminant scenes, we apply its prediction uniformly across all pixels. ReMIWB and our method are trained end-to-end on both single- and multi-illuminant scenes using each combination of primary camera and support cameras. We also compare with LSMI-U, a single-image multi-illuminant method with available code and weights\footnote{AID~\cite{AID} has no public code; we report its published numbers in Table~\ref{tab:lsmi_abl}.}. Results are shown in Table~\ref{tab:main}.

Our method outperforms LSMI-U and ReMIWB in every configuration, and outperforms Two-cam everywhere except single-illuminant simulated data, where Two-cam is marginally better (by 0.01-0.08 on mean angular error). This result is expected, as single-illuminant scenes captured by cameras with distinct spectral sensitivities are the exact design target of Two-cam. On the real pairs, however, Two-cam reaches $2.88^\circ-3.55^\circ$ (vs. $1.04^\circ-1.26^\circ$ for ours), suggesting that the simulated pairs favor methods built on the inter-camera transform; we discuss this further in the supplementary material. On multi-illuminant scenes, the single global estimate of Two-cam fails, with errors 3--5$\times$ higher than ours.

\subsection{Qualitative Results} \label{sec:qual_results}
We present qualitative results for the real multi-illuminant multi-camera case in Figure~\ref{fig:lsmi_qualitative_main}. a) presents examples using Nikon as the primary camera, while b) presents examples in which Galaxy is the primary. From left to right, we show the support image, the primary image, the results of LSMI-U~\cite{LSMI}, Two-cam~\cite{TwoCam} and ReMIWB~\cite{TransformerWB}, our results, and the ground truth. Each result shows the mean angular error in the bottom-left corner and the per-pixel error map in the bottom-right corner. Our model achieves superior results, as shown by the fruits on the table or the chair in the top image, by the bed sheets and the wall in the second image, by the vase on the table in the third image, or by the wooden floor in the bottom one. It is also worth noting how, in the second image, ReMIWB retains traces of the support view, producing artifacts in non-overlapping regions. Our method shows no such artifacts.

% ============================================================
% ABLATIONS
% ============================================================
\subsection{Ablations}\label{sec:ablations}

\paragraph{Support views on real smartphone captures.}
To study how the model uses support views on real smartphone data, we evaluate on S25U~\cite{s25u}, where each scene has a single illuminant. Table~\ref{tab:results_s25} reports results for every combination of primary and support cameras: each of ST, T, and W serves as the primary, with one or both of the other cameras as support. We also include two single-image methods, FC4~\cite{FC4} and C4~\cite{C4}, applied to the primary image.

For every primary camera, our method achieves the lowest mean error and, in its best configuration, the lowest median error. Our method requires no alignment between views, yet still benefits from the additional images. The benefit, however, depends on the primary camera and the support views. For ST, both T and W improve performance, with the largest improvement obtained when both are used. For T, the W camera is a more useful individual support view than ST, while combining both views yields the largest improvement. For W, ST gives the lowest mean and T the lowest median, and adding both supports brings no further gain.

In comparison, Two-cam performs substantially worse on this dataset. This is partly because Two-cam relies on homography-based alignment, which is inadequate in scenes with nearby objects due to parallax. To give this method the best chance, we estimate a separate homography for each scene. ReMIWB, despite supporting multiple input views, does not consistently benefit from additional images, and its performance often degrades as more views are provided. Accepting multiple views is not enough; the fusion must also exploit the information in the additional views.

\paragraph{View contribution.}
To quantify the impact of each support camera and evaluate robustness to missing views at test time, we take our multi-view model trained on S25U with ST as the primary camera and T and W as support views, and progressively remove support inputs during inference. We also compare against a dedicated single-view model trained solely on ST (Single-view ST). Table~\ref{tab:views_st1} reports the mean and median angular error across these configurations. Using all available views (Full model) achieves the lowest error across both metrics. Removing either support camera causes only a slight increase in error, with the removal of W degrading accuracy slightly more than the removal of T. Both support cameras provide useful cues, with W contributing marginally more than T. When both support views are dropped at test time (ST only), the error increases noticeably, yet remains close to the dedicated Single-view ST model. Fusing all available cameras gives the lowest error, and the model degrades gracefully when support views are missing at inference.

\begin{table}[t!]
  \centering
  \caption{Angular error ($^\circ$) of the ST+T+W model that uses ST as primary and T+W as support views on S25U. One or both support views are removed at test time. Single-view ST is a dedicated model trained only using ST as input view. \textbf{Best} results in bold.}
  \footnotesize
  \setlength{\tabcolsep}{4pt}
  \begin{tabular}{@{}lcc@{}}
    \toprule
    Views at test time & Mean $\downarrow$ & Median $\downarrow$ \\
    \midrule
    Full model (ST + T + W)         & \textbf{1.41}            & \textbf{0.94} \\
    W removed (ST + T)              & 1.45            & 0.95 \\
    T removed (ST + W)              & 1.43            & 0.95 \\
    ST only (both supports removed) & 1.73            & 1.25 \\
    \midrule
    Single-view ST                  &  1.61               & 1.07      \\
   % Wrong-scene supports            & $2.76 \pm 0.13$ & $2.05 \pm 0.12$ \\
    \bottomrule
  \end{tabular}
    \label{tab:views_st1}
\end{table}

\begin{table}[t!]
  \centering
    \caption{Angular error ($^\circ$) $\pm$ std of the ST+T+W model that uses ST as primary and T+W as support views on S25U. Full model reproduces the testing procedure of Table~\ref{tab:results_s25}. Shift applies a random per-image shift to the support frames, over 3 random draws.}
  \footnotesize
  \setlength{\tabcolsep}{4pt}
  \begin{tabular}{@{}lcc@{}}
  \toprule
    Alignment distortion & Mean & Median \\
    \midrule
    Full model (no distortion)        & 1.41            & 0.94 \\
    Shift, random ($\pm$64\,px)       & $1.42 \pm 0.01$ & $0.94 \pm 0.02$ \\
 %   Flip / $\pm$90\textdegree{} / 180\textdegree{} rotation & $1.41 \pm 0.00$ & $0.93 \pm 0.00$ \\
    \bottomrule
  \end{tabular}
  \label{tab:alignment_distortion_ST}
\end{table}

\paragraph{Alignment robustness.}
In real smartphone camera arrays, differences in viewpoint and focal length introduce parallax, preventing pixel-level correspondence across views. To verify that our model does not rely on spatial alignment, we evaluate the ST+T+W model on S25U with random per-image spatial shifts applied to the support frames (T and W) relative to the primary view (ST) at test time. Table~\ref{tab:alignment_distortion_ST} reports the mean and median angular error compared with the unshifted full model. Shifts of up to $\pm$64 pixels leave the median error unchanged and the mean error virtually identical, with minimal variance. As expected from the absence of positional embeddings, the joint attention aggregates illuminant cues by content rather than spatial position. The real LSMI pairs in Table~\ref{tab:main}, where overlap and relative scale vary from scene to scene, point to the same conclusion.

\paragraph{Single-view multi-illuminant estimation.}
While our model is designed to fuse multiple camera views, the same architecture also processes a single image without structural modifications. To evaluate this setting, we test our network with a single input view and compare against dedicated single-image multi-illuminant methods, LSMI-U~\cite{LSMI} and AID~\cite{AID}, on LSMI. We evaluate two variants of our model, a compact configuration (\textit{Ours (s f24)}) and a wider configuration (\textit{Ours (s f48)}). Table~\ref{tab:lsmi_abl} reports the parameter count, FLOPs, and mean and median angular error for each method. With a single input image, the compact \textit{f24} variant outperforms LSMI-U with a fraction of its parameters and FLOPs, and is competitive with AID. The wider \textit{f48} variant further reduces the error and outperforms AID on all three cameras. The model remains effective even when no support cameras are available.

\begin{table}[t]
\centering
\caption{Single-view multi-illuminant results on LSMI (Angular error ($^\circ$)). Med.: median. \textbf{Best} result in bold.} 
\footnotesize
\setlength{\tabcolsep}{2.5pt}
\begin{tabular}{@{}l cc cc cc cc@{}}
\toprule
 & \multicolumn{6}{c}{MAE $\downarrow$} & & \\
\cmidrule(lr){2-7}
 & \multicolumn{2}{c}{Galaxy} & \multicolumn{2}{c}{Nikon} & \multicolumn{2}{c}{Sony} & Params & FLOPs \\
\cmidrule(lr){2-3} \cmidrule(lr){4-5} \cmidrule(lr){6-7}
\multirow{-3}{*}{Method} & Mean & Med. & Mean & Med. & Mean & Med. & (M) & (G) \\
\midrule
IFFCC~\cite{IFFCC}  & 1.98 & 1.79 & 2.11 & 1.48 & 1.93 & 1.72 & 0.12  & --    \\
LSMI-U~\cite{LSMI}  & 2.24 & 1.82 & 1.92 & 1.54 & 2.00 & 1.75 & 55.78 & 56.86 \\
AID~\cite{AID}      & 1.64 & 1.27 & 1.71 & 1.34 & 1.61 & 1.35 & --    & --    \\
\midrule
Ours (s f24)        & 1.63 & 1.29 & 1.81 & 1.49 & 1.54 & \textbf{1.25} & 0.05 & 4.86 \\
Ours (s f48)        & \textbf{1.52} & \textbf{1.21} & \textbf{1.53} & \textbf{1.10} & \textbf{1.47} & 1.27 & 0.16 & 18.07 \\
\bottomrule
\end{tabular}
\label{tab:lsmi_abl}
\end{table}

% ============================================================
% CONCLUSIONS
% ============================================================

% ============================================================
% CONCLUSIONS   
% ============================================================
% ============================================================
% CONCLUSION
% ============================================================
%\section{Conclusion}
\section{Conclusion}

The multiple cameras on a smartphone see the same scene with different fields of view and different spectral sensitivities, and both differences carry information about the illumination. We used this observation for multi-illuminant white balance, where it is challenging to resolve the illumination at every pixel from a single image. A compact transformer fuses the views through joint attention over patch tokens, with no registration and no fixed number of inputs, and outperforms existing multi-camera methods on real and simulated camera pairs.

\noindent\textbf{Limitations.} The main limitation of this work is the lack of suitable data. No dataset captures mixed-illuminant scenes with the cameras of one smartphone and per-pixel ground truth, and our simulated pairs depend on color correction matrices that may favor methods built on the inter-camera transform. Capturing an LSMI-style dataset with smartphone cameras is targeted for future work.
%    \clearpage

\section*{LLM usage statement}
LLMs assisted the authors with grammar correction (Claude and Gemini), language polishing (Claude and Gemini), and code development (Claude). The authors take full responsibility for the content of this paper.
{
    \small
    \bibliographystyle{ieeenat_fullname}
    \bibliography{main}
}

% WARNING: do not forget to delete the supplementary pages from your submission 
\clearpage
\setcounter{page}{1}            % optional: restart page numbers for the supp
\setcounter{section}{0}
\setcounter{figure}{0}
\setcounter{table}{0}
\setcounter{equation}{0}
\renewcommand{\thesection}{S\arabic{section}}
\renewcommand{\thefigure}{S\arabic{figure}}
\renewcommand{\thetable}{S\arabic{table}}
\renewcommand{\theequation}{S\arabic{equation}}
% hyperref needs unique link targets, or links to Fig. S1 jump to Fig. 1
\renewcommand{\theHsection}{S\arabic{section}}
\renewcommand{\theHfigure}{S\arabic{figure}}
\renewcommand{\theHtable}{S\arabic{table}}
\renewcommand{\theHequation}{S\arabic{equation}}

\clearpage
\setcounter{page}{1}
\maketitlesupplementary

\providecommand{\simtodo}[1]{\textcolor{red}{[TODO: #1]}}

%\section*{Overview}
\noindent This supplementary material is organized as follows:
\begin{itemize}[leftmargin=2em, itemsep=1pt]
\item \Cref{sec:supp_sim} gives details on the construction of the simulated pairs in LSMI.
\item \Cref{sec:supp_aug} explains the aligned crop augmentation.
\item \Cref{sec:add_results} presents additional quantitative and qualitative results on the LSMI dataset.
\item \Cref{sec:add_qualitative} shows qualitative results on the S25U dataset.
\item \Cref{sec:add_atention} presents examples of attention maps captured by our method.
\end{itemize}

\section{Simulating multi-camera, multi-illuminant pairs from LSMI}
\label{sec:supp_sim}

\begin{figure*}[t]
  \centering
  \includegraphics[width=\linewidth]{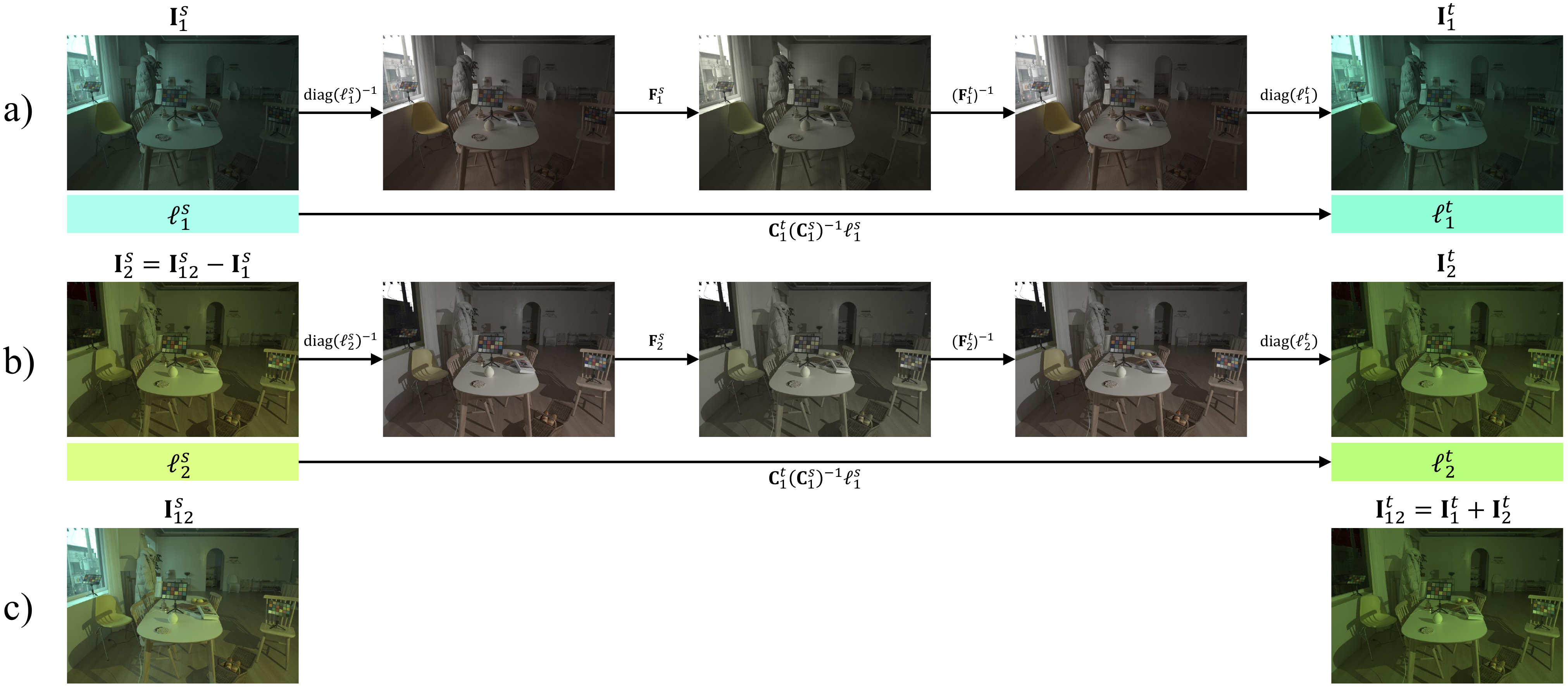}
  \caption{Simulation example using Nikon as source and Sony as target. a) The image under light~1, $\mathbf{I}_1$, is white-balanced with its ground-truth light $\boldsymbol{\ell}^s_1$, converted to XYZ with the Nikon forward matrix, converted to white-balanced Sony raw with the inverse Sony forward matrix, and multiplied by the light in Sony raw, $\boldsymbol{\ell}^t_1$. 
  b) The same for light~2, whose source image is recovered as $\mathbf{I}_2 = \mathbf{I}_{12} - \mathbf{I}_1$ clipped at 0. c) The source and target two-light image. Target is the sum of the mapped single-illuminant images images. Brightness adjusted for better visibility.}
  \label{fig:supp_sim}
\end{figure*}

To build the simulated pairs we extend the camera-to-camera mapping of CCMNet~\cite{ccmnet} from single-illuminant images to the multi-illuminant scenes of LSMI~\cite{LSMI}. From each LSMI scene captured by a \emph{source} camera~$s$, we simulate the same scene, from the same viewpoint and under the same lights, as captured by a \emph{target} camera~$t$. Sec.~\ref{sec:supp_sim_single} summarizes single illuminant mapping taken from CCMNet and Sec.~\ref{sec:supp_sim_multi} describes how we extend it to multi-illuminant scenes. Fig.~\ref{fig:supp_sim} gives an overview.

% ---------------------------------------------------------------------

% ---------------------------------------------------------------------
\subsection{Single illuminant mapping}
\label{sec:supp_sim_single}

For an image lit by a single light~$k$, we use the mapping of CCMNet. Let $\mathbf{I}^s_k$ be a single-illuminant image from the source camera lit by $\boldsymbol{\ell}^s_k\in\mathbb{R}^3$, the light's raw chromaticity in the source camera, normalized so that its green component is~1. We want to find $\mathbf{I}^t_k$, the equivalent image seen by the target camera. To do so, we follow CCMNet~\cite{ccmnet} imaginary camera augmentation. $\boldsymbol{\ell}^s_k$ is converted to XYZ with the inverse source color matrix ($\mathbf{C}^s_k$), and to target raw with the target color matrix ($\mathbf{C}^t_k$), which gives $\boldsymbol{\ell}^{t}_k$, eq.~\ref{eq:supp_ell}. 

\begin{equation}
  \boldsymbol{\ell}^{t\prime}_k = \mathbf{C}^t_k\,(\mathbf{C}^s_k)^{-1}\,\boldsymbol{\ell}^s_k,
  \qquad
  \boldsymbol{\ell}^t_k = \frac{\boldsymbol{\ell}^{t\prime}_k}{\left[\boldsymbol{\ell}^{t\prime}_k\right]_G},
  \label{eq:supp_ell}
\end{equation}

The image is white-balanced with $\boldsymbol{\ell}^s_k$, converted to XYZ with the source forward matrix ($\mathbf{F}^s_k$), converted to white-balanced target raw with the inverse target forward matrix ($\mathbf{F}^t_k$), and multiplied by $\boldsymbol{\ell}^t_k$ to add the illumination in the target image. At every pixel~$p$,

\begin{equation}
  \mathbf{M}^{s \rightarrow t}_k = \operatorname{diag}\left(\boldsymbol{\ell}^t_k\right)
                 (\mathbf{F}^t_k)^{-1}\,\mathbf{F}^s_k\,
                 \operatorname{diag}\left(\boldsymbol{\ell}^s_k\right)^{-1},
  \label{eq:supp_M}
\end{equation}

\begin{equation}
  \mathbf{I}^t_k(p) = \mathbf{M}^{s \rightarrow t}_k\,\mathbf{I}^s_k(p).
  \label{eq:supp_map}
\end{equation}

As in CCMNet, matrices $\mathbf{C}$ and $\mathbf{F}$ come from each camera's DNG metadata and are interpolated linearly in inverse correlated color temperature (CCT) between their two calibration illuminants. We compute CCTs with Robertson's method~\cite{Robertson68}, and we clip the interpolation weight to $[0,1]$, so a light whose CCT falls outside the calibration range (Standard Illuminant~A to D65, the calibration illuminants in the DNG metadata of all three cameras) uses the matrices of the nearest calibration illuminant. 
A few saturated LED illuminants fall outside the gamut of the target camera, i.e., a channel becomes negative or near zero after conversion. We bring them back into gamut by desaturating them toward D65 (gamut clipping toward the white point).

% ---------------------------------------------------------------------
\subsection{Multi illuminant mapping}
\label{sec:supp_sim_multi}

Because $\mathbf{M}^{s \rightarrow t}_k$ depends on the light, a mixed image cannot be mapped
with a single matrix: there is no single CCT at which to evaluate Eq.~\eqref{eq:supp_M} so we map each light separately. LSMI does not capture lights 2 and 3 alone. In a scene with $K$ lights, light~1 is always on, and LSMI provides the captures $\mathbf{I}_1$ and $\mathbf{I}_{12}$, and, when $K=3$,
also $\mathbf{I}_{13}$ and $\mathbf{I}_{123}$. After black-level subtraction
and normalization, we recover the source image under each light alone as
LSMI does to compute its mixture maps:
\begin{equation}
  \mathbf{I}^s_k = \max\left(\mathbf{I}^s_{1k}-\mathbf{I}^s_1,\, 0\right),
  \label{eq:supp_layers}
\end{equation}
for $k = 2, 3$ (LSMI scenes have at most three lights). The maximum is taken per-pixel and per channel. We map each $\mathbf{I}^s_k$ with its own $\mathbf{M}^{s \rightarrow t}_k$ and add the results. The target image for LSMI set of lights~$c\in\{1,12,13,123\}$ is:
\begin{equation}
    \mathbf{I}^t_c = \sum_{k\in c}\mathbf{M}^{s \rightarrow t}_k\mathbf{I}^s_k.
  \label{eq:multi_ill_sim}
\end{equation}

\paragraph{Different FOV in LSMI}
In LSMI, even the real pairs have similar FOVs, whereas the S25U cameras have zoom ratios of $0.6\times$, $1\times$ and $3\times$. For LSMI images we take the \emph{full} frame and a \emph{crop} centered in the frame with half its width and height, which corresponds to a $2\times$ zoom. Both views, and their ground-truth maps, are resized to a height of $H=256$ pixels.

% ---------------------------------------------------------------------
\paragraph{Simulation assumptions}
For every scene, the simulation gives two views under the same lights. Compared with real camera pairs, it makes four simplifications.
\textit{i)} Under light~$k$, the target view is the source view multiplied by $\mathbf{M}^{s\rightarrow t}_k$ (Eq.~\eqref{eq:supp_M}), which is built from the light's chromaticity. This is exactly the assumption of Two-cam~\cite{TwoCam}, which estimates the illuminant from the transform between the two views, and it explains the low median errors of Two-cam on simulated single-illuminant scenes. Real camera pairs may also have illuminant-dependent transforms, but there the relation is noisy.
\textit{ii)} The mapping is linear in the source response, so surfaces that the source camera cannot distinguish under a light remain indistinguishable in the target camera, whereas real pairs can separate such surfaces.
\textit{iii)} The views have no parallax, and their pixel correspondences are known exactly. 
\textit{iv)} The target view inherits the noise and lens shading of the source camera.
Simulated pairs therefore offer a controlled setting, and the real Nikon--Galaxy pairs and the S25U dataset show how the method performs in practice.

\section{Aligned random-crop augmentation}\label{sec:supp_aug}
During training, we augment the input views with random resized crops. Cropping each view independently can produce crops that share little or no content, because the same pixel coordinates correspond to different scene points in cameras with different fields of view (FOV). We therefore crop all views around approximately the same scene point.
Let $s \geq 1$ be the relative scale factor between the small-FOV and the large-FOV camera, i.e., the ratio of their focal lengths in pixels, which is known from the camera metadata. We sample a square crop of side $c \in [162, 256]$ pixels centered at $\mathbf{p}$ (measured from the image center) in the small-FOV image, and a crop of the same size centered at $\mathbf{p}/s$ in the large-FOV image. Since the large-FOV camera covers an $s$ times wider field, its crop contains the small-FOV crop plus a margin around it. All crops are resized to $256\times256$. At test time, we use the central square of each view.
This procedure only makes use of $s$ and assumes approximately coaxial cameras. It does not register the views, and no correspondences are estimated at training or test time.

\section{Additional LSMI results} \label{sec:add_results}
\begin{figure*}[ht!]
\newcommand{\lsmihead}[2]{\rlap{\hspace*{#1\textwidth}\makebox[0.135049\textwidth][c]{\footnotesize #2}}}%
\noindent
\lsmihead{0.003340}{Support}%
\lsmihead{0.140207}{Primary}%
\lsmihead{0.314672}{LSMI~\cite{LSMI}}%
\lsmihead{0.451363}{Two-cam~\cite{TwoCam}}%
\lsmihead{0.588053}{ReMIWB~\cite{TransformerWB}}%
\lsmihead{0.724744}{Ours}%
\lsmihead{0.861434}{GT}\\[1pt]
\includegraphics[width=\textwidth]{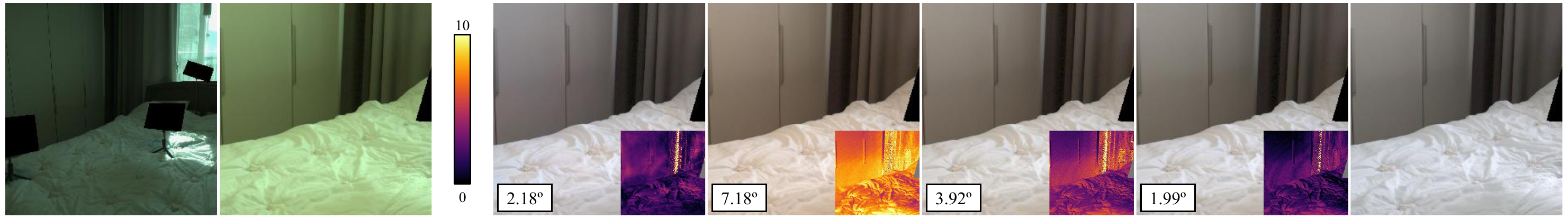}\\
\includegraphics[width=\textwidth]{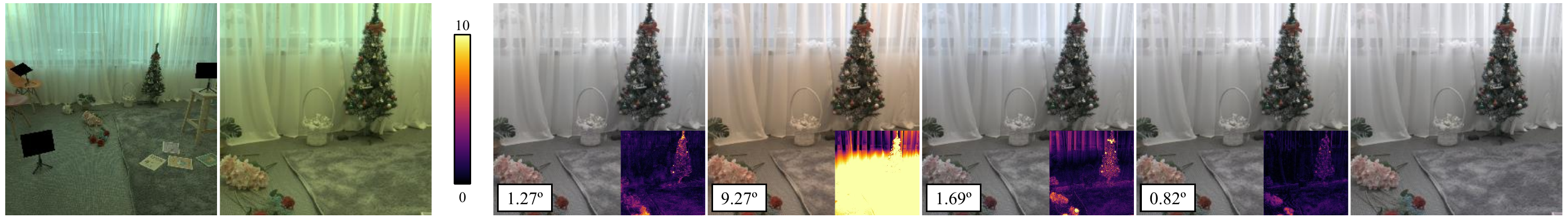}\\
\includegraphics[width=\textwidth]{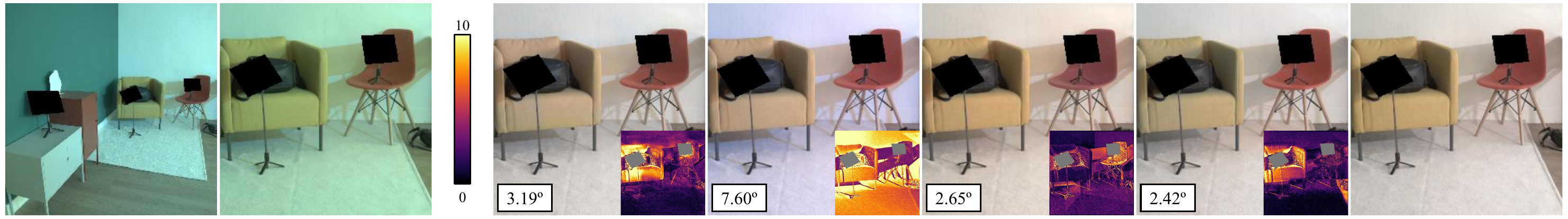}\\
\includegraphics[width=\textwidth]{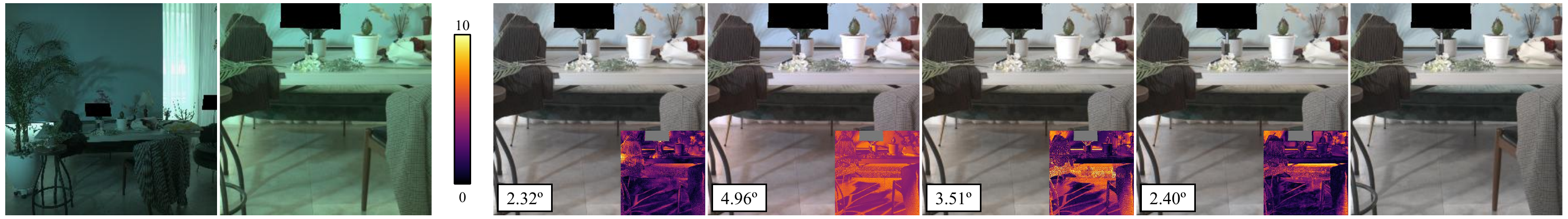}\\
\includegraphics[width=\textwidth]{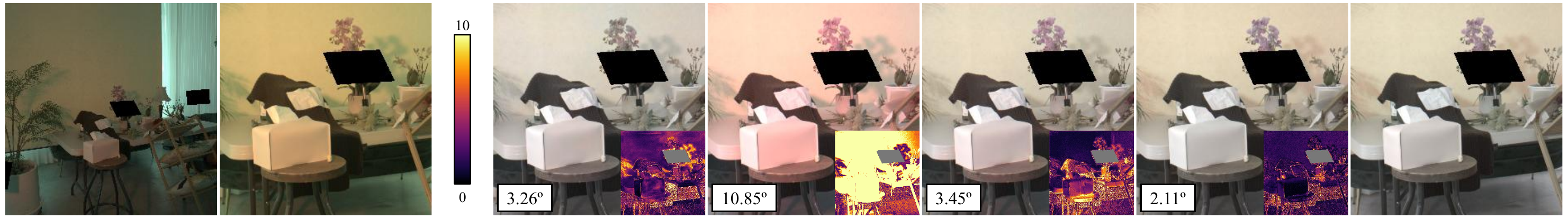}\\
\includegraphics[width=\textwidth]{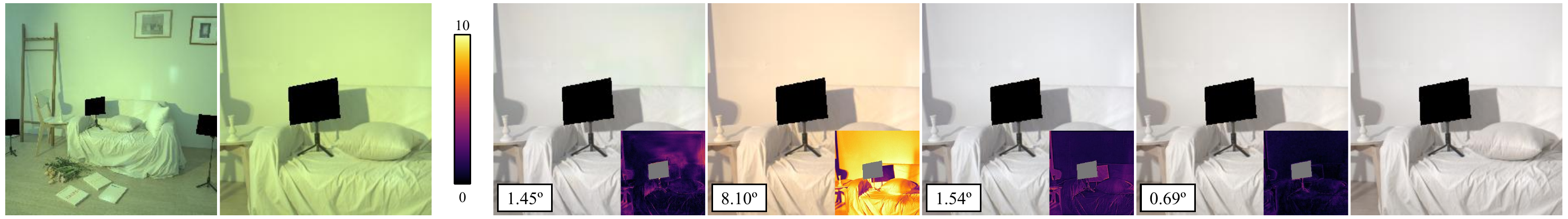}\\
\includegraphics[width=\textwidth]{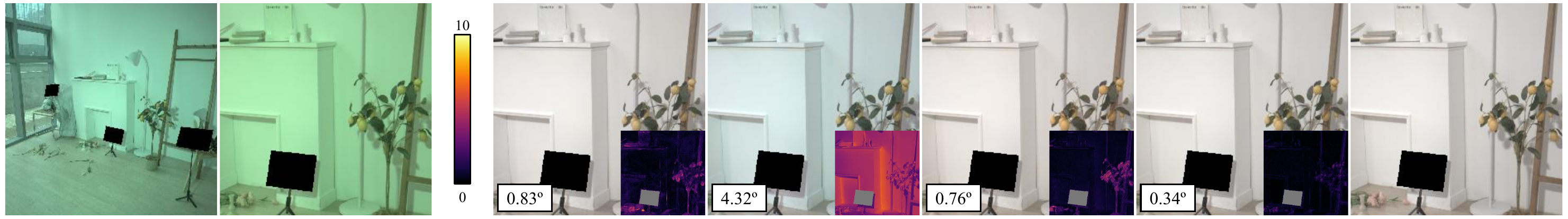}\\
\includegraphics[width=\textwidth]{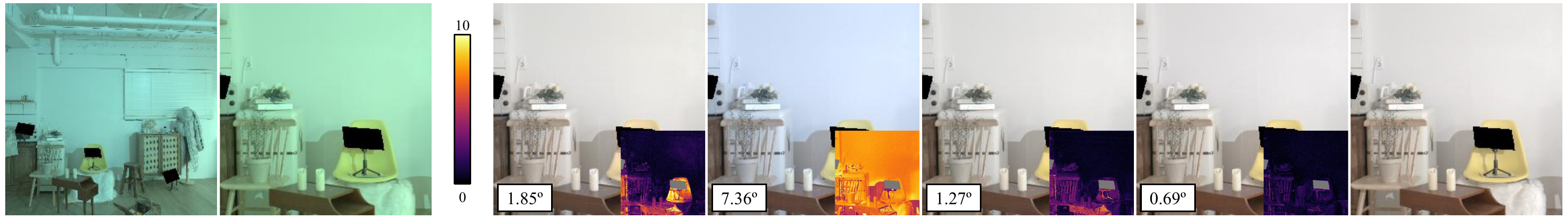}
\caption{Qualitative results on the real split of the LSMI dataset using Galaxy crop as primary view and Nikon as support. From left to right: the support image, the primary input image, the white-balanced outputs of LSMI-U, Two-cam, ReMIWB and our method, and the ground truth. The number in the bottom-left box is the mean angular error ($^\circ$) of the per-pixel illuminant with respect to the ground truth illuminant. The plot in the bottom-right is the per-pixel error. Images are shown in camera raw RGB with an sRGB gamma curve for better visualization.}
\label{fig:lsmi_galaxy_primary}
\end{figure*}

\begin{figure*}[t!]
\newcommand{\lsmihead}[2]{\rlap{\hspace*{#1\textwidth}\makebox[0.135049\textwidth][c]{\footnotesize #2}}}%
\noindent
\lsmihead{0.003340}{Support}%
\lsmihead{0.140207}{Primary}%
\lsmihead{0.314672}{LSMI~\cite{LSMI}}%
\lsmihead{0.451363}{Two-cam~\cite{TwoCam}}%
\lsmihead{0.588053}{ReMIWB~\cite{TransformerWB}}%
\lsmihead{0.724744}{Ours}%
\lsmihead{0.861434}{GT}\\[1pt]
\includegraphics[width=\textwidth]{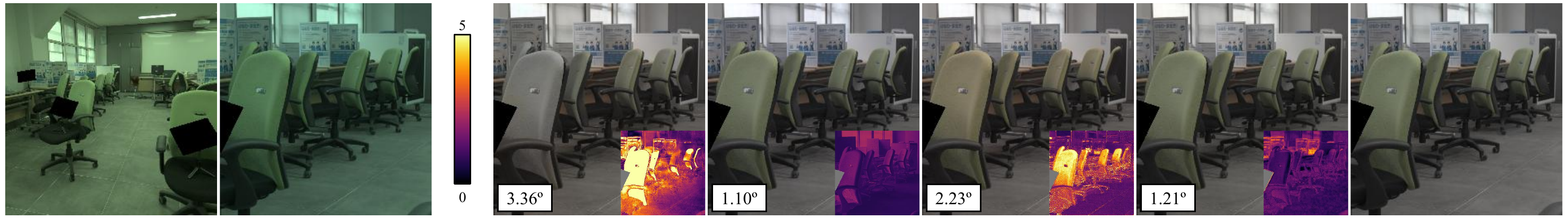}\\
\includegraphics[width=\textwidth]{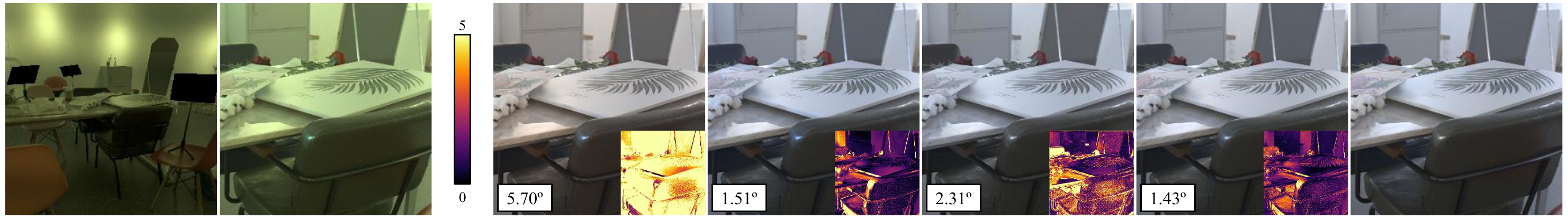}\\
\includegraphics[width=\textwidth]{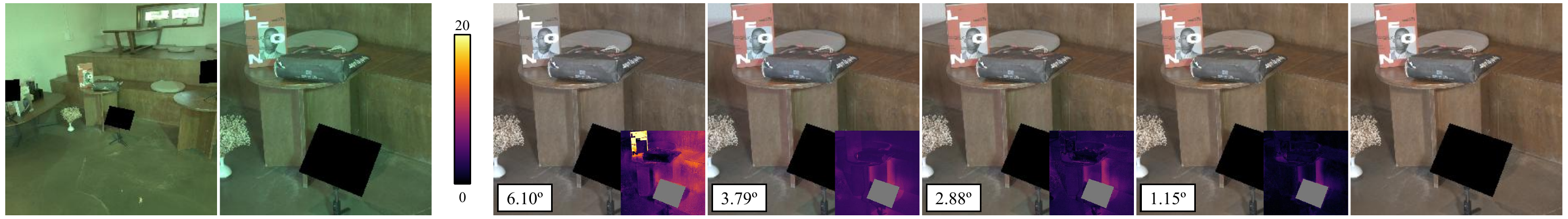}\\
\includegraphics[width=\textwidth]{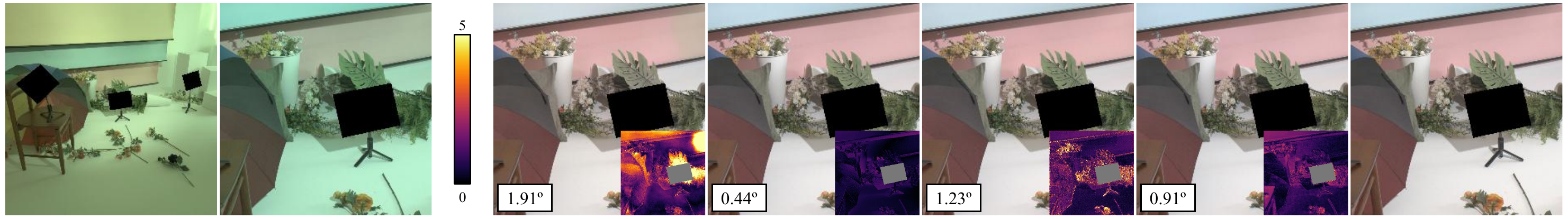}\\
\includegraphics[width=\textwidth]{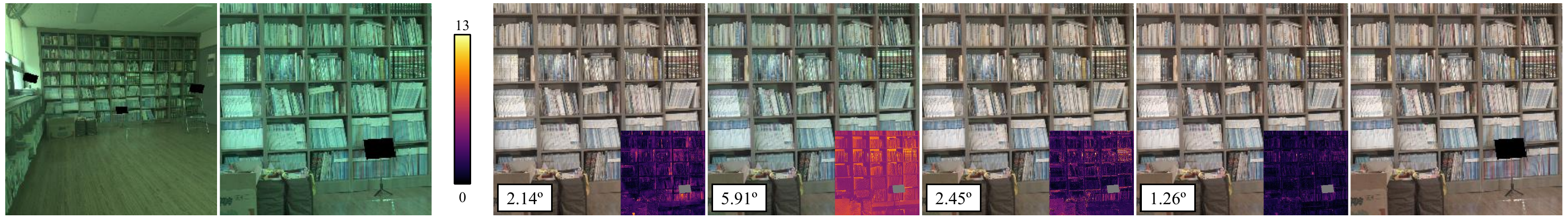}\\
\includegraphics[width=\textwidth]{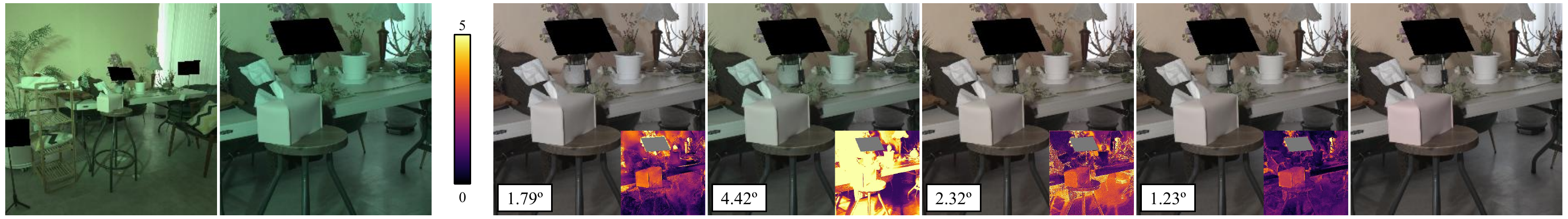}\\
\includegraphics[width=\textwidth]{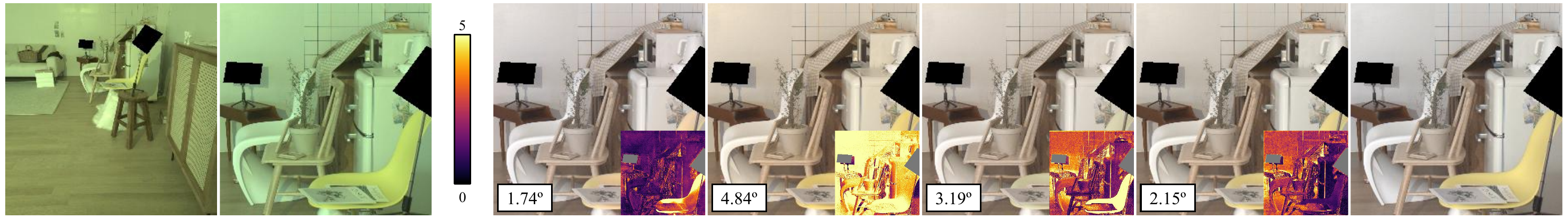}\\
\includegraphics[width=\textwidth]{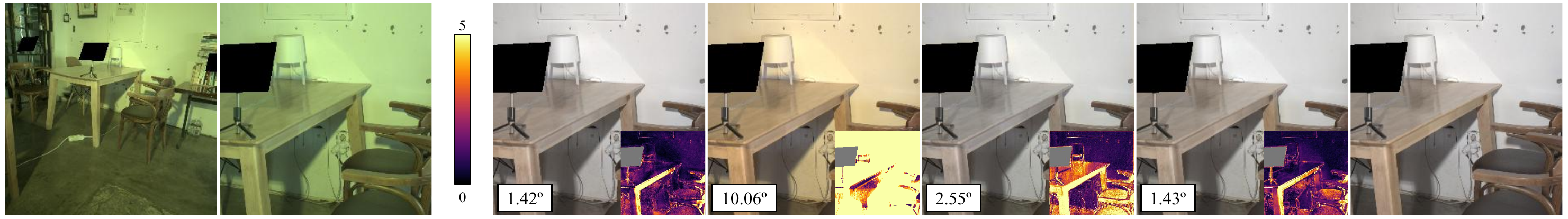}
\caption{Qualitative results on the real split of the LSMI dataset using Nikon crop as primary view and Galaxy as support. From left to right: the support image, the primary input image, the white-balanced outputs of LSMI-U, Two-cam, ReMIWB and our method, and the ground truth. The number in the bottom-left box is the mean angular error ($^\circ$) of the per-pixel illuminant with respect to the ground truth illuminant. The plot in the bottom-right is the per-pixel error. Images are shown in camera raw RGB with an sRGB gamma curve for better visualization.}
\label{fig:lsmi_nikon_primary}
\end{figure*}

Table~\ref{tab:sup_mse} shows the MSE results for the experiments reported in the paper for models trained using Nikon and Galaxy as primary cameras. Table~\ref{tab:sup_p_sony} shows Angular Error and MSE results for the simulated pairs using Sony as primary. Results are consistent with the rest of the simulated pairs. There are no real pairs between Sony and either Nikon or Galaxy.
Figs.~\ref{fig:lsmi_galaxy_primary} and~\ref{fig:lsmi_nikon_primary} show additional qualitative examples for the real LSMI Nikon--Galaxy pairs. Our model is more accurate than the baselines on colored surfaces, such as the Christmas tree and the yellowish background wall in Fig.~\ref{fig:lsmi_galaxy_primary}, and the green and yellow chairs and the colorful walls in Fig.~\ref{fig:lsmi_nikon_primary}.

\begin{table*}[t]
\centering
\caption{MSE on LSMI pairs, measured on the primary view, a center crop with half the FOV of the support view. Angular errors for the same models are reported in Table 1 of the main paper. The top block uses Nikon and the bottom block uses Galaxy as the primary camera. The header row of each block gives the support camera for every column group. Single and multi ill.\ denote test scenes with one and with two or three illuminants. Lower is better.
Highlighted \bestcap{best} and \secondcap{second-best}.}
\vspace{-1mm}
\small
\setlength{\aboverulesep}{0pt}
\setlength{\belowrulesep}{0pt}
\renewcommand{\arraystretch}{1.2}
\resizebox{\linewidth}{!}{%
\setlength{\tabcolsep}{4pt}%
\begin{tabular}{@{}lcccccc;{2pt/2pt}cccccc|cccccc@{}}
\toprule
 & \multicolumn{6}{c;{2pt/2pt}}{Real} & \multicolumn{12}{c@{}}{Simulated} \\
\cmidrule(lr){2-7} \cmidrule(l){8-19}
 & \multicolumn{3}{c}{Single ill.} & \multicolumn{3}{c;{2pt/2pt}}{Multi ill.}
 & \multicolumn{3}{c}{Single ill.} & \multicolumn{3}{c|}{Multi ill.}
 & \multicolumn{3}{c}{Single ill.} & \multicolumn{3}{c@{}}{Multi ill.} \\
\cmidrule(lr){2-4} \cmidrule(lr){5-7} \cmidrule(lr){8-10} \cmidrule(lr){11-13}
\cmidrule(lr){14-16} \cmidrule(l){17-19}
Method & Mean & Med. & Tri. & Mean & Med. & Tri.
       & Mean & Med. & Tri. & Mean & Med. & Tri.
       & Mean & Med. & Tri. & Mean & Med. & Tri. \\
%% ---------------------------------------------------------------- Nikon primary
\midrule
\textit{Nikon primary}
 & \multicolumn{6}{c;{2pt/2pt}}{\textit{Galaxy support}}
 & \multicolumn{6}{c|}{\textit{Galaxy support}}
 & \multicolumn{6}{c@{}}{\textit{Sony support}} \\
LSMI-U \cite{LSMI}
& 3.48 & 0.73 & 1.19 & 6.61 & 3.03 & 3.50
& 2.72 & 0.67 & 0.82 & 5.99 & 2.87 & 3.16
& 2.72 & 0.67 & 0.82 & 5.99 & \second{2.87} & \second{3.16} \\
Two-cam \cite{TwoCam}
& 4.18 & 0.61 & 1.10 & \na{31.68} & \na{9.07} & \na{13.01}
& \best{0.26} & \best{0.01} & \best{0.03} & \na{76.96} & \na{12.45} & \na{18.55}
& 2.01 & \second{0.24} & \second{0.43} & \na{427.95} & \na{30.62} & \na{70.68} \\
ReMIWB \cite{TransformerWB}
& \second{2.32} & \second{0.58} & \second{0.73} & \second{4.49} & \second{2.48} & \second{2.78}
& 0.85 & 0.23 & 0.31 & \second{3.93} & \second{2.18} & \second{2.58}
& \second{1.73} & 0.55 & 0.84 & \second{4.99} & 2.98 & 3.84 \\
\cdashline{1-19}[2pt/2pt]
Ours
& \best{1.41} & \best{0.15} & \best{0.36} & \best{3.65} & \best{1.65} & \best{1.90}
& \second{0.48} & \second{0.05} & \second{0.09} & \best{2.69} & \best{1.40} & \best{1.61}
& \best{1.45} & \best{0.13} & \best{0.20} & \best{3.94} & \best{1.67} & \best{2.15} \\
%% ---------------------------------------------------------------- Galaxy primary
\midrule
\textit{Galaxy primary}
 & \multicolumn{6}{c;{2pt/2pt}}{\textit{Nikon support}}
 & \multicolumn{6}{c|}{\textit{Nikon support}}
 & \multicolumn{6}{c@{}}{\textit{Sony support}} \\
LSMI-U \cite{LSMI}
& 5.50 & 1.99 & 3.09 & \second{12.07} & \second{7.66} & 8.89
& 5.15 & 1.80 & 2.54 & \second{13.54} & 8.39 & 8.77
& 5.15 & 1.80 & 2.54 & 13.54 & 8.39 & 8.77 \\
Two-cam \cite{TwoCam}
& 22.85 & 2.92 & 5.03 & \na{141.31} & \na{42.69} & \na{49.22}
& \second{1.66} & \second{0.42} & \second{0.53} & \na{143.78} & \na{13.71} & \na{20.79}
& \second{1.38} & \second{0.36} & \second{0.53} & \na{161.56} & \na{19.42} & \na{36.52} \\
ReMIWB \cite{TransformerWB}
& \second{4.04} & \second{1.45} & \second{1.98} & 12.33 & 8.18 & \second{8.67}
& \second{2.67} & 1.00 & 1.33 & 13.67 & \second{7.99} & \second{8.54}
& 2.39 & 1.03 & 1.43 & \second{12.25} & \second{6.53} & \second{7.50} \\
\cdashline{1-19}[2pt/2pt]
Ours
& \best{2.06} & \best{0.36} & \best{0.68} & \best{7.23} & \best{4.21} & \best{4.77}
& \best{1.52} & \best{0.21} & \best{0.55} & \best{7.39} & \best{3.24} & \best{4.07}
& \best{1.52} & \best{0.27} & \best{0.47} & \best{7.56} & \best{3.77} & \best{4.20} \\
\bottomrule
\end{tabular}}
\label{tab:sup_mse}
%\vspace{-1mm}
\end{table*}

\begin{table*}[t]
\centering
\caption{Angular error ($^\circ$, top) and MSE (bottom) on LSMI pairs using Sony as the primary camera, measured on the primary view, a center crop with half the FOV of the support view. Single and multi ill.\ denote test scenes with one and with two or three illuminants. Lower is better for both metrics. Highlighted \bestcap{best} and \secondcap{second-best}. }
\vspace{-1mm}
\small
\setlength{\aboverulesep}{0pt}
\setlength{\belowrulesep}{0pt}
\renewcommand{\arraystretch}{1.2}
\resizebox{\ifdim\width>\linewidth\linewidth\else\width\fi}{!}{%
\setlength{\tabcolsep}{4pt}%
\begin{tabular}{@{}lcccccc|cccccc@{}}
\toprule
 & \multicolumn{12}{c@{}}{Simulated} \\
\cmidrule(l){2-13}
 & \multicolumn{6}{c|}{Sony -- Nikon} & \multicolumn{6}{c@{}}{Sony -- Galaxy} \\
\cmidrule(lr){2-7} \cmidrule(l){8-13}
 & \multicolumn{3}{c}{Single ill.} & \multicolumn{3}{c|}{Multi ill.}
 & \multicolumn{3}{c}{Single ill.} & \multicolumn{3}{c@{}}{Multi ill.} \\
\cmidrule(lr){2-4} \cmidrule(lr){5-7} \cmidrule(lr){8-10} \cmidrule(l){11-13}
Method & Mean & Med. & Tri. & Mean & Med. & Tri.
       & Mean & Med. & Tri. & Mean & Med. & Tri. \\
%% ---------------------------------------------------------------- Angular error
\midrule
\multicolumn{7}{@{}l|}{\textit{Angular error ($^\circ$)}} & \multicolumn{6}{c@{}}{} \\
LSMI-U \cite{LSMI}
& 2.17 & 1.67 & 1.81 & 3.32 & 3.04 & 3.14
& 2.17 & 1.67 & 1.81 & 3.32 & 3.04 & 3.14 \\
Two-cam \cite{TwoCam}
& \second{1.54} & \second{1.04} & \second{1.17} & \na{7.79} & \na{5.30} & \na{5.52}
& \second{0.57} & \second{0.30} & \second{0.32} & \na{4.45} & \na{3.01} & \na{3.47} \\
ReMIWB \cite{TransformerWB}
& 1.60 & 1.25 & 1.38 & \second{2.68} & \second{2.46} & \second{2.53}
& 0.73 & 0.58 & 0.64 & \second{2.28} & \second{2.13} & \second{2.15} \\
\cdashline{1-13}[2pt/2pt]
Ours
& \best{0.86} & \best{0.56} & \best{0.60} & \best{1.81} & \best{1.63} & \best{1.68}
& \best{0.35} & \best{0.23} & \best{0.26} & \best{1.62} & \best{1.45} & \best{1.49} \\
%% ---------------------------------------------------------------- MSE
\midrule
\multicolumn{7}{@{}l|}{\textit{MSE}} & \multicolumn{6}{c@{}}{} \\
LSMI-U \cite{LSMI}
& 4.73 & 2.01 & 2.29 & 11.46 & 6.25 & 6.71
& 4.73 & 2.01 & 2.29 & 11.46 & 6.25 & 6.71 \\
Two-cam \cite{TwoCam}
& 15.72 & \second{0.20} & \second{0.38} & \na{144.20} & \na{24.72} & \na{37.76}
& 16.13 & \best{0.03} & \best{0.04} & \na{49.91} & \na{8.74} & \na{13.66} \\
ReMIWB \cite{TransformerWB}
& \second{2.41} & 0.67 & 0.97 & \second{6.83} & \second{3.55} & \second{3.90}
& \second{0.90} & \second{0.23} & 0.28 & \second{5.47} & \second{2.22} & \second{2.73} \\
\cdashline{1-13}[2pt/2pt]
Ours
& \best{1.20} & \best{0.13} & \best{0.21} & \best{4.39} & \best{1.82} & \best{2.17}
& \best{0.38} & \best{0.03} & \second{0.07} & \best{4.80} & \best{1.49} & \best{1.76} \\
\bottomrule
\end{tabular}}
\label{tab:sup_p_sony}
\end{table*}

%\vspace{-2mm}
\section{S25U qualitative results} \label{sec:add_qualitative}
\begin{figure*}[p]
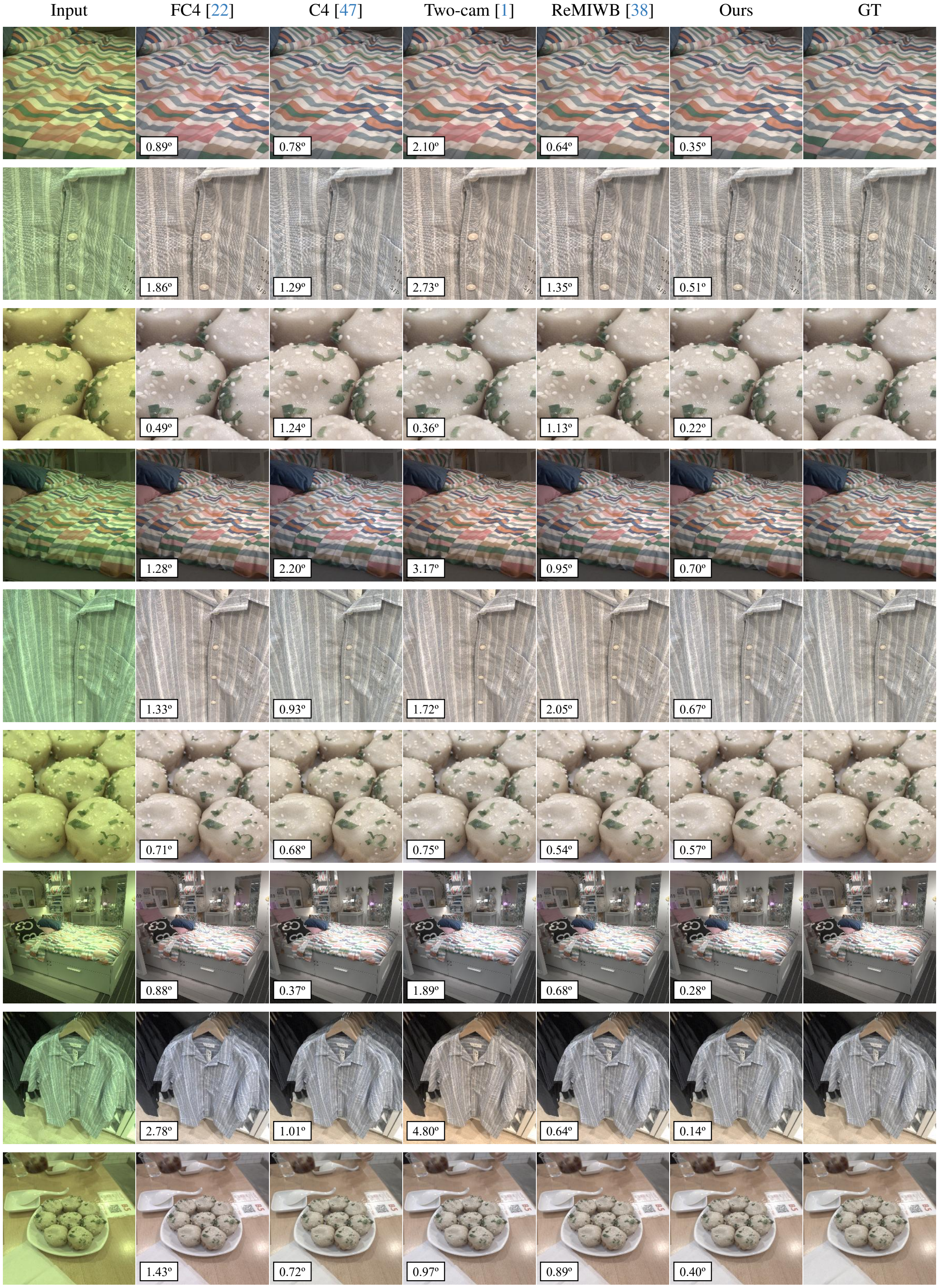

\newlength{\sufigw}\setlength{\sufigw}{0.86\textwidth}
\newcommand{\shead}[2]{\rlap{\hspace*{#1\sufigw}\makebox[0.141106\sufigw][c]{\footnotesize #2}}}%
\newcommand{\srow}[2]{\includegraphics[width=\sufigw]{figures/qualitative_s25u/#1/#2.pdf}}%
\centering
\makebox[\sufigw][l]{%
\shead{0.002076}{Input}%
\shead{0.144523}{FC4~\cite{FC4}}%
\shead{0.286974}{C4~\cite{C4}}%
\shead{0.429425}{Two-cam~\cite{TwoCam}}%
\shead{0.571876}{ReMIWB~\cite{TransformerWB}}%
\shead{0.714327}{Ours}%
\shead{0.856777}{GT}}\\[1pt]
\srow{ST}{img_0106}\\
\srow{ST}{img_0102}\\
\srow{ST}{img_0152}\\
\srow{T}{img_0106}\\
\srow{T}{img_0102}\\
\srow{T}{img_0152}\\
\srow{W}{img_0106}\\
\srow{W}{img_0102}\\
\srow{W}{img_0152}
\caption{Qualitative results on the S25U dataset. From left to right: the input image, the white-balanced outputs of FC4, C4, Two-cam best model, ReMIWB and our method (both using all additional images as support), and the ground truth. The number in the bottom-left box is the mean angular error ($^\circ$) of the per-pixel illuminant with respect to the ground truth illuminant. Images are shown in camera raw RGB with an sRGB gamma curve for better visualization.}
\label{fig:s25u_qualitative}
\end{figure*}

%\vspace{-2mm}
Fig.~\ref{fig:s25u_qualitative} shows qualitative results on the S25U dataset for three scenes, each captured by the three cameras of the phone. Every capture is used once as the primary view, with the other two cameras as support: rows 1--3, 4--6 and 7--9 use the ST, T and W cameras as the primary view, respectively. FC4~\cite{FC4} and C4~\cite{C4} only use the primary image. Since Two-cam~\cite{TwoCam} takes a single support view, we report it with the support camera that gives the lower error. ReMIWB~\cite{TransformerWB} and our model use both support views, with the model trained in the all-support setting. 

\section{Attention maps} \label{sec:add_atention}
\begin{figure*}[t!]
\newcommand{\attnP}{0.1589\linewidth}% image / attention panel
\newcommand{\attnC}{0.0466\linewidth}% colorbar panel
\newcommand{\attnhead}[2]{\makebox[#1][c]{\footnotesize\begin{tabular}[b]{@{}c@{}}#2\end{tabular}}}%
\newcommand{\attnheader}{\noindent\makebox[\linewidth][l]{%
  \attnhead{\attnP}{Primary}%
  \attnhead{\attnP}{Attn.\ map}%
  \hspace*{\attnC}%
  \attnhead{\attnP}{Attn.\ map}%
  \attnhead{\attnP}{Support}%
  \attnhead{\attnP}{Attn.\ map}%
  \attnhead{\attnP}{Support}}\\[1pt]}%
% ---- Row macros: one PDF per row ---------------------------------------------
% Two supports (S25U): full width
\newcommand{\attnrowtwo}[1]{\noindent\makebox[\linewidth][l]{%
  \includegraphics[width=\linewidth]{#1}}\\[1pt]}%
% One support (LSMI): 4 panels + colorbar, same scale, left-aligned
\newcommand{\attnrowone}[1]{\noindent\makebox[\linewidth][l]{%
  \includegraphics[width=\dimexpr\attnP*4+\attnC\relax]{#1}}\\[1pt]}%
\centering
\attnheader
\attnrowtwo{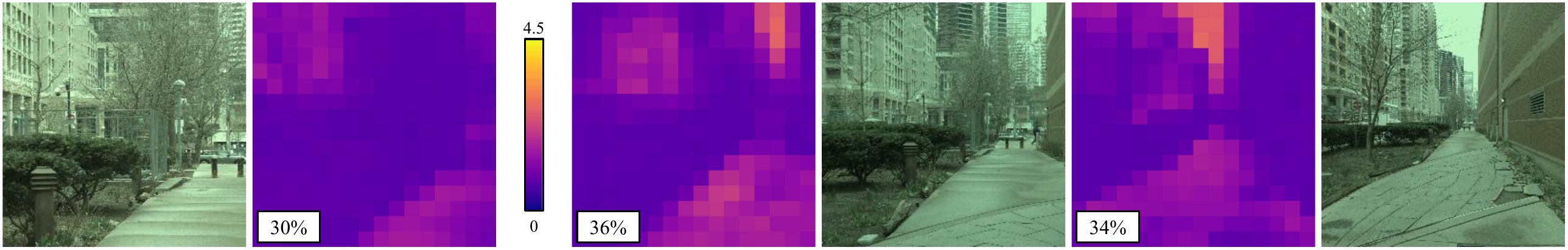}
\attnrowtwo{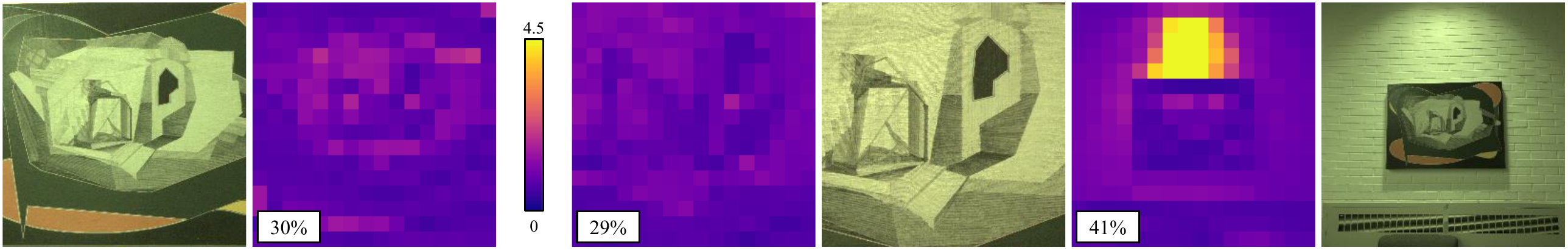}
\attnrowtwo{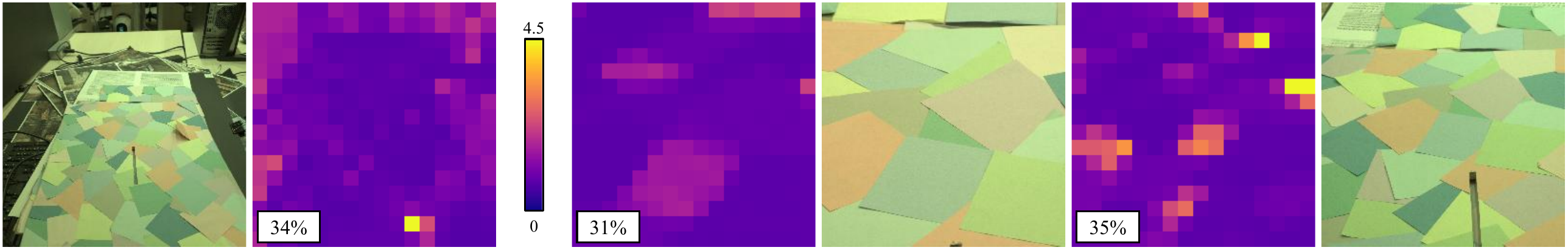}
\attnrowone{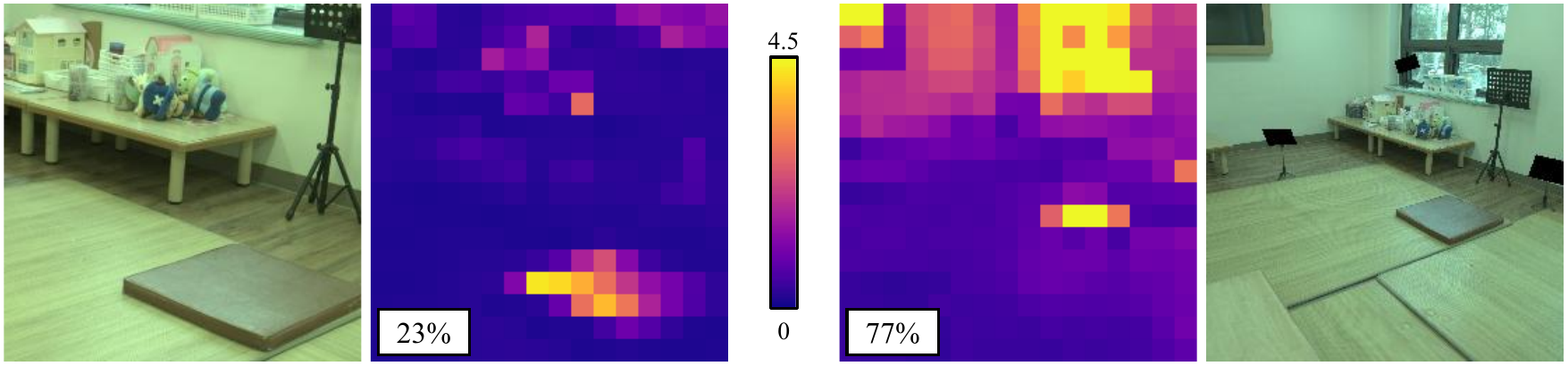}
\attnrowone{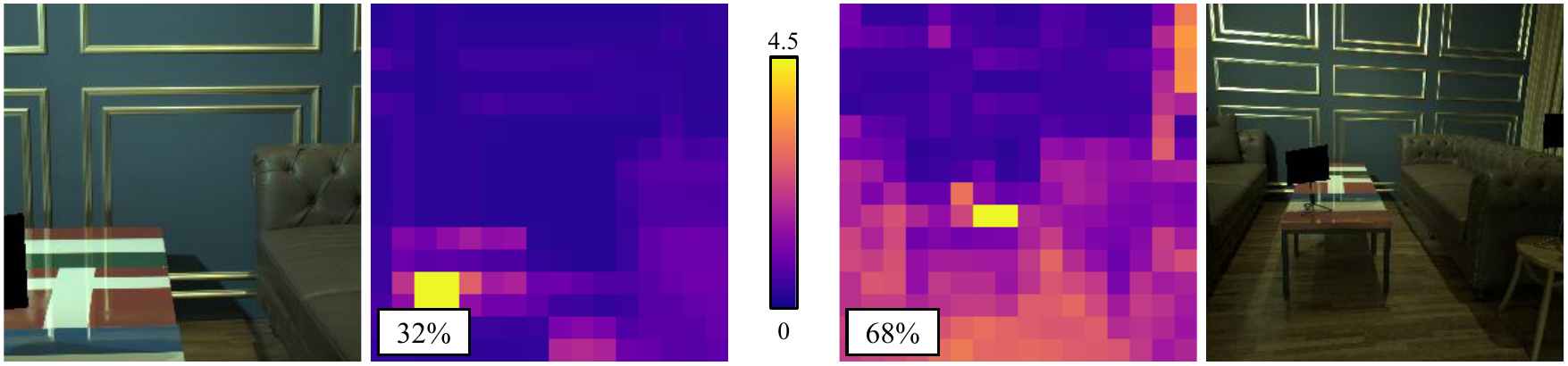}
\attnrowone{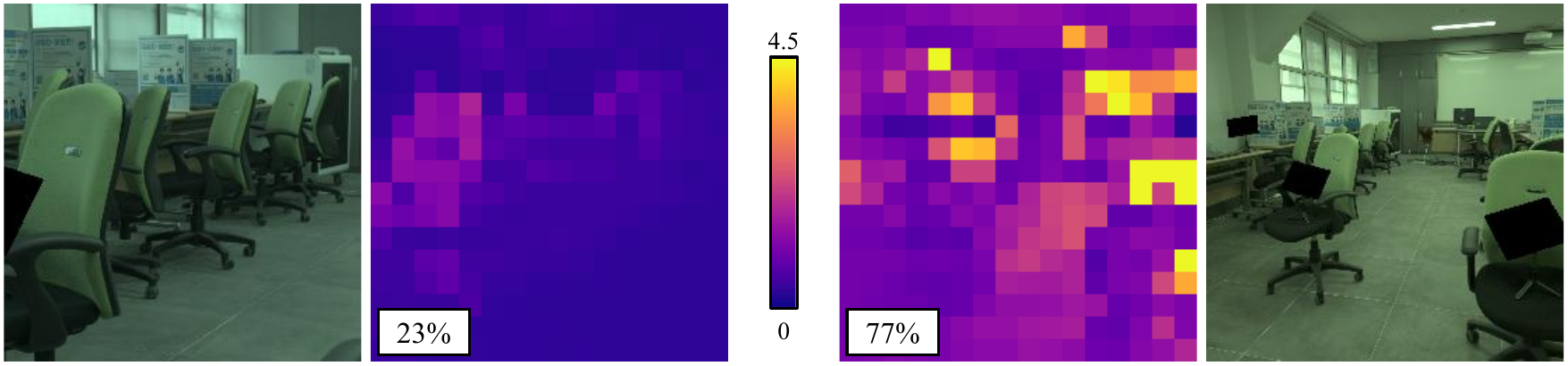}
\attnrowone{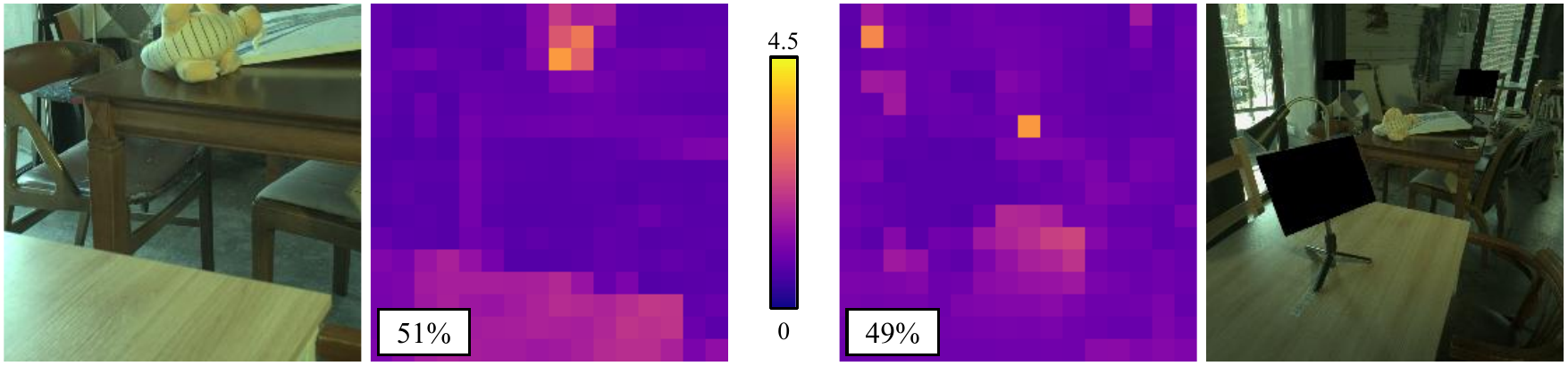}
\caption{Attention maps on real images. Each row shows the primary image, its attention map, the shared color scale, and, for each support image, its attention map followed by the support image. Rows with a single support come from LSMI and rows with two supports come from S25U. The percentage in the bottom left square is the attention share of each view. Images are shown in camera raw RGB with an sRGB gamma curve for better visualization.}
\label{fig:attention_maps}
\end{figure*}

%\vspace{-1.5mm}
Fig.~\ref{fig:attention_maps} shows the attention of the primary view tokens, averaged over heads, split between the primary view and each support view. The percentage on each map is that view's share of the attention. Nothing in the architecture or the loss forces the model to use the support views. Instead, the primary view never receives more than its uniform share $1/M$, where $M$ is the number of views, so most of the attention goes to the supports. This attention is not spread evenly. In large-FOV supports, it concentrates on light sources and white patches that are not visible in the primary view, which are the most informative regions about the illuminant (rows 2, 4, 6 on Fig.~\ref{fig:attention_maps}). We also see attention peaks on objects of the same color in all views (rows 3, 4 on Fig.~\ref{fig:attention_maps}). The model has therefore learned to look for illuminant information in the support views, and it relates them to the primary view without any explicit correspondence.

\end{document}